\documentclass[10pt,twocolumn,letterpaper]{article}

\usepackage[pagenumbers]{cvpr}      % To produce the REVIEW version
\usepackage{multirow}
\usepackage{algorithm}
\usepackage{algpseudocode}
\usepackage{rotating}
\usepackage{mathtools}
\usepackage{pifont}

\usepackage{soul}

\usepackage{color}
\usepackage{colortbl}
\usepackage{overpic}
\usepackage{pifont}
\definecolor{RedColor}{rgb}{0.949,0.275, 0.224}
\definecolor{OrangeColor}{rgb}{0.914,0.541,0.0.141}
\definecolor{GreenColor}{rgb}{0.137,0.573,0.565}

\definecolor{gold}{HTML}{E9E154}

\newcommand{\inlinesection}[1]{\vspace{1mm} \noindent {\bf #1}}
\usepackage{pgfplots}
\pgfplotsset{compat=1.18}

\definecolor{cvprblue}{rgb}{0.21,0.49,0.74}
\usepackage[pagebackref,breaklinks,colorlinks,allcolors=cvprblue]{hyperref}

\def\confName{CVPR}
\def\confYear{2027}

\title{OSKA: Open-Schema Skeleton Construction for Diverse Animal Anatomy}
\author{%
  Tianye Ding$^1$\quad
  Qixing Huang$^1$ \quad
  Georgios Pavlakos$^1$
  \\
  $^1$University of Texas at Austin \quad
  \\
}

\begin{document}
\twocolumn[{%
\renewcommand\twocolumn[1][]{#1}%
\maketitle

\includegraphics[width=1.0\linewidth]{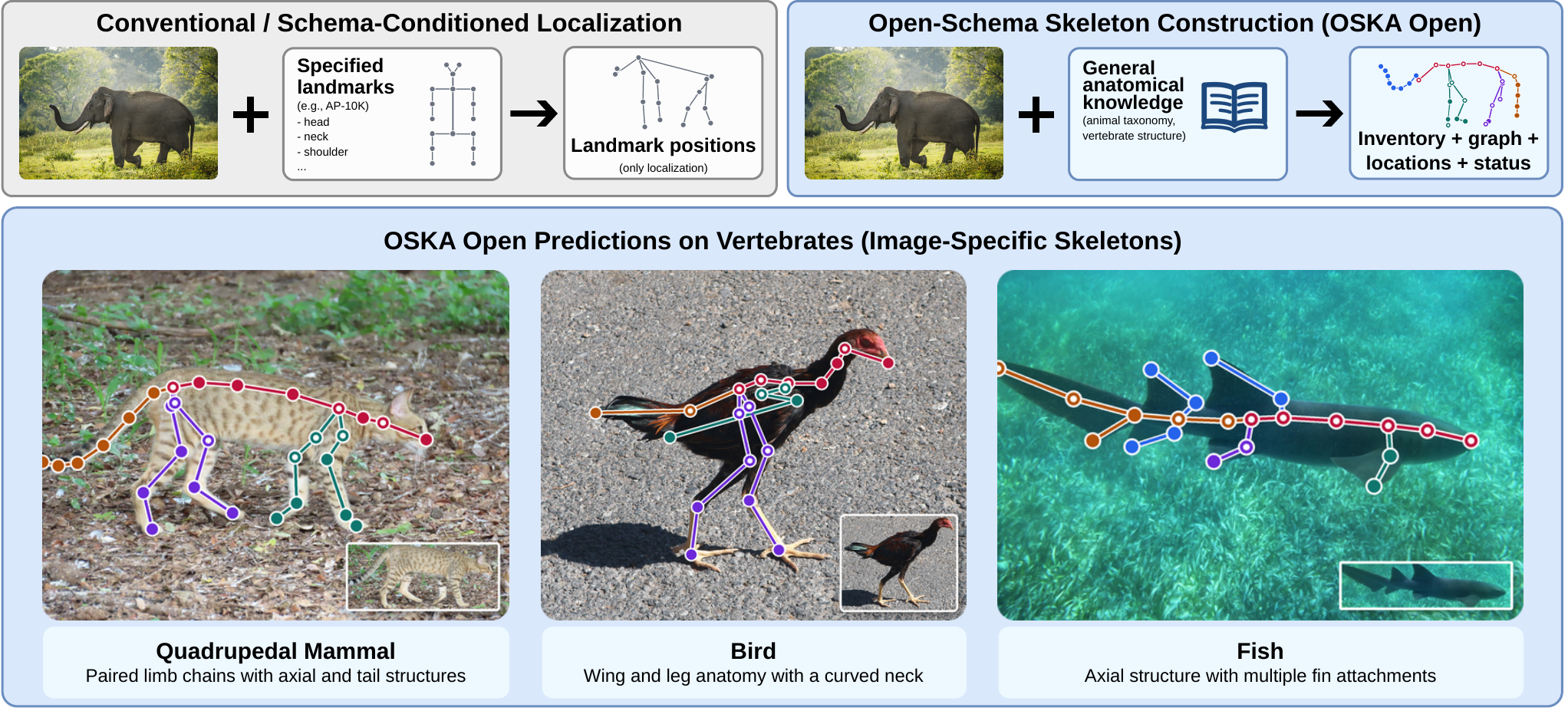}
    \captionof{figure}{
        \textbf{Open-schema skeleton construction.}
        \textbf{Top left:} Conventional methods localize supplied landmarks, assuming a predefined skeleton schema.
        \textbf{Top right:} Our task instead infers the image-specific landmark inventory, connectivity, locations, and placement statuses from general anatomical knowledge.
        \textbf{Bottom:} OSKA predictions in the Open setting, without species labels or landmark definitions.
        Colors denote anatomical parts:
        {\color{red}axial},
        {\color{teal}forelimbs, wings, and pectoral fins},
        {\color{violet}hindlimbs and pelvic fins},
        {\color{orange}tail}, and
        {\color{blue}unpaired fins}.
        %Zoom in for details.
}
    \vspace{5mm}
\label{fig:teaser}
}]

%%%%%%%%% MAIN PAPER (8 pages)
%\input{sec/0_abstract}
\begin{abstract}
Animal pose estimation typically localizes predefined anatomical landmarks, but the diversity of animal anatomy makes this assumption limiting.
Different animals require different landmarks, connections, and skeletal representations.
We introduce \emph{open-schema skeleton construction}, a task in which the anatomical skeleton itself must be inferred from a single image, including which landmarks are applicable, how they connect, where they lie, and whether their locations can be reliably established.
We propose \emph{OSKA}, a training-free agentic framework that leverages the anatomical knowledge of vision-language models (VLMs) to construct image-specific skeletons.
Rather than predicting the entire skeleton at once, OSKA first identifies anatomical parts and their connections, then progressively grounds individual landmarks using local visual evidence and previously established structure, withholding coordinates that the image does not support.
We further introduce \emph{VerteSkel}, an expert-adjudicated benchmark spanning 100 vertebrate species across ten body plans.
Our experiments reveal that directly prompting a frontier VLM frequently fails to localize anatomical joints, even when their identities are provided.
Without a predefined landmark schema, OSKA achieves 58.7\% joint coverage, compared with 47.2\% for direct prediction using the same VLM and 57.9\% for individual annotators scored against the adjudicated reference.
With the reference landmark inventory provided, OSKA improves joint coverage from 48.4\% to 61.2\%.
%
% Our approach and benchmark will be made publicly available.
%
Project website: \href{https://jerrygcding.github.io/oska/}{\texttt{https://jerrygcding.github.io/oska/}}
\end{abstract}

\section{Introduction}
\label{sec:intro}

Animal pose estimation represents animal posture and articulation through anatomical landmarks, supporting the study of movement, behavior, and morphology.
Existing methods typically localize a predefined set of keypoints, specified by a dataset, category-specific template, or user annotations~\cite{mathis2018deeplabcut, yu2021ap10k, ng2022animal}.
However, the diversity of animal anatomy challenges this formulation: a quadruped template has no place for an elephant's trunk and prescribes hind limbs that an orca lacks.
Category-agnostic and open-vocabulary methods relax fixed landmark vocabularies through support examples or textual and visual prompts~\cite{xu2022pomnet, yang2024xpose, lu2026gkdt, rusanovsky2024capex}, while others infer relations among supplied keypoints~\cite{hirschorn2024graphcape, rao2026gencape}.
Yet these approaches still assume that the relevant landmarks are specified in advance.
The limitation is therefore not merely one of localization: \emph{the skeletal structure is prescribed before the image is examined}.
To represent diverse anatomy, we must move beyond localizing predefined keypoints toward \emph{constructing the skeleton itself}.

We introduce \emph{open-schema skeleton construction} (\cref{fig:teaser}), where both the anatomical structure and its image-space grounding are inferred from a single image.
Given an RGB image of a vertebrate, the goal is to predict a skeleton $\mathcal{S}=(\mathcal{K},\mathcal{E})$, determining which landmarks are applicable, how they connect, and where they lie.
The representation adapts to the depicted anatomy, including variable-length structures such as tails and necks.
Importantly, the model must distinguish landmarks observed directly, inferred from indirect evidence, and those whose locations cannot be reliably established.
In the \emph{Open} setting, no species label, landmark list, or connectivity template is provided.

Vision-language models (VLMs) offer a promising foundation for this task because they encode broad anatomical knowledge across species.
However, we find that \emph{knowing anatomy is not the same as locating it} (\cref{fig:diagnosis,sec:diagnosis}).
Even when given the reference landmark inventory, a frontier VLM frequently fails to localize anatomical landmarks correctly.
Many missed joints are clearly visible, while others are assigned coordinates despite insufficient image evidence.
These failures reveal a fundamental bottleneck: knowing which anatomical structures to represent does not ensure that their image locations can be established.

We address this challenge with \textbf{OSKA}, a training-free agentic framework that uses VLMs to construct anatomical skeletons through progressive reasoning and visual grounding (\cref{fig:method}).
Rather than predicting the entire skeleton at once, OSKA first identifies the main body parts and determines their landmarks and connections.
It then grounds each landmark individually, using local image inspection and previously placed landmarks to guide its predictions.
When the image provides insufficient evidence, OSKA withholds the corresponding coordinate.
Structural critics check the resulting skeleton for consistency, while auxiliary 3D reconstruction helps reason about occluded anatomy.
By separating \emph{what landmarks to predict} from \emph{where to place them}, OSKA constructs skeletons adapted to the anatomy of each animal.

To evaluate this task, we introduce \emph{VerteSkel}, an expert-adjudicated benchmark spanning 100 vertebrate species and ten body plans, with image-specific reference skeletons.
Without a predefined landmark schema, OSKA improves joint coverage from 47.2\% to 58.7\% and fidelity from 48.3\% to 63.1\% compared with direct prediction using the same VLM.
A single prompt containing all of OSKA's instructions reaches only 48.4\%, indicating that the gains stem from the construction procedure rather than from the instructions alone.
When the reference landmark inventory is provided, coverage further increases to 61.2\%.
These results demonstrate the potential of moving beyond predefined keypoint schemas toward image-specific anatomical skeleton construction.

\noindent Our contributions are threefold:
\begin{itemize}
    \item \textbf{Open-schema skeleton construction.}
    We formulate animal pose estimation as predicting the landmark inventory, connectivity, image locations, and placement statuses rather than assuming a predefined skeleton.
    \item \textbf{A benchmark for diverse anatomy.}
    We introduce VerteSkel, an expert-adjudicated benchmark of 100 vertebrate species with image-specific skeletons and evaluation of landmark grounding and connectivity.
    \item \textbf{Structure-first grounding.}
    We identify the gap between anatomical knowledge and spatial localization and develop OSKA, a training-free framework for progressive skeleton construction.
\end{itemize}

\section{Related Work}
\label{sec:related}

\inlinesection{Animal and category-agnostic pose estimation.}
Animal pose estimation relies on landmark sets defined in advance, either by users of behavioral tools such as DeepLabCut~\cite{mathis2018deeplabcut} and SLEAP~\cite{pereira2022sleap} or by benchmark protocols such as AP-10K~\cite{yu2021ap10k}, APT-36K~\cite{yang2022apt}, and Animal Kingdom~\cite{ng2022animal}.
SuperAnimal~\cite{ye2024superanimal} unifies heterogeneous annotations into a shared vocabulary, and Zeng \etal~\cite{zeng2024towards} identify the lack of standardized joint definitions across datasets as an obstacle to fine-grained pose estimation.
Parhy \etal~\cite{parhy2026improving} further document ambiguities in AP-10K landmark definitions and placements, motivating more rigorous annotation guidelines.
Category-agnostic pose estimation extends localization to unseen categories by transferring keypoint definitions from annotated support images~\cite{xu2022pomnet, shi2023capeformer, nguyen2024escape, chen2024metapoint, peng2026unleashing} or through visual and textual prompts~\cite{yang2024xpose, lu2026gkdt}.
Text-conditioned variants remove the support images~\cite{rusanovsky2024capex, kim2025capellm, zhu2026capenext}, and graph-based methods exploit supplied~\cite{hirschorn2024graphcape} or inferred~\cite{rao2026gencape} relations among keypoints.
All of these methods localize landmark identities established through prompts, support annotations, or category conventions.
We instead require the landmark inventory and its connectivity to be determined from the image, together with whether each landmark can be placed at all.

\inlinesection{Landmark discovery and articulated structure.}
Unsupervised landmark discovery learns repeatable keypoints without labels~\cite{jakab2018unsupervised, tourani2024poseguided}, but the discovered points are not organized into named anatomical skeletons.
Articulated reconstruction and rigging often assume predefined skeletons~\cite{biggs2018creatures, wu2023magicpony, baran2007automatic, guo2025animatable}, but LASR~\cite{yang2021lasr} and SAOR~\cite{aygun2024saor} recover articulated shape without category-specific skeletons, and UniRig~\cite{zhang2025unirig} generates variable skeletal hierarchies for 3D models.
These methods target geometry or animation rigs rather than a named 2D anatomical graph whose placements are justified by a single photograph.

\inlinesection{VLM grounding and agentic visual reasoning.}
VLMs increasingly support pointing: MolmoPoint~\cite{clark2026molmopoint} introduces grounding tokens, Rex-Omni~\cite{jiang2026rexomni} detects objects and keypoints through next-point prediction, and Talking Points~\cite{rusanovsky2026talkingpoints} separates describing a point from localizing it.
Agentic methods interleave reasoning with actions and observations~\cite{yao2022react}, search images selectively~\cite{wu2024v, shao2024visual}, sketch intermediate visual states~\cite{hu2024sketchpad}, refine outputs with feedback~\cite{madaan2023selfrefine, shinn2023reflexion}, and fold long interaction histories~\cite{sun2026context}.
These methods provide general mechanisms for visual reasoning and interaction, whereas OSKA addresses the construction of an image-specific anatomical graph through structured prediction and grounding.
We use single-image 3D reconstruction~\cite{chen2026sam3d} only as auxiliary geometric evidence.

\section{Open-Schema Skeleton Construction}
\label{sec:task}

\subsection{Task Definition}
\label{sec:task_def}

Given an image $I$ of a vertebrate, the goal is to construct an anatomical skeleton $\mathcal{S}=(\mathcal{K},\mathcal{E})$, where $\mathcal{K}=\{k_i\}_{i=1}^{N}$ is a set of landmarks and $\mathcal{E}$ defines their parent--child connections.
The skeleton forms a tree rooted along the axial structure, with appendages connected at their anatomical attachment points.
Unlike conventional pose estimation, the landmark identities, their number $N$, and the connectivity $\mathcal{E}$ are all predicted rather than provided.
Each landmark has an anatomical name $n_i$, an image coordinate $\mathbf{u}_i$ when available, and a placement status $s_i$:
\begin{equation}
k_i=(n_i,\mathbf{u}_i,s_i),\qquad
s_i\in\{\text{observed},\text{inferred},\text{pruned}\}.
\label{eq:landmark}
\end{equation}
An \emph{observed} landmark is localized from direct visual evidence, while an \emph{inferred} landmark is placed using indirect cues, such as neighboring landmarks, anatomical connections, or bilateral symmetry.
A \emph{pruned} landmark receives no coordinate, either because it is anatomically inapplicable or because the image does not provide sufficient evidence for its location.
Importantly, these cases are distinct: an inapplicable landmark should not belong to the skeleton, whereas an unlocatable landmark may belong to the anatomy even if its position cannot be determined.
We retain the reason for pruning and use \emph{not locatable} in the reference annotations only for anatomically applicable landmarks whose positions cannot be reliably established.

\noindent\textbf{Landmark roles.}
We distinguish \emph{joints} at articulations and appendage attachments, \emph{terminals} at anatomical endpoints, and \emph{samples} along continuous structures such as the spine, neck, tail, or trunk.
Unlike joints and terminals, which correspond to distinct anatomical locations, the number of samples can vary with the depicted curvature.
Thus, valid skeletons of the same animal can differ in landmark count.

\noindent\textbf{Evaluation settings.}
In the \emph{Open} setting, the model receives general vertebrate conventions and a non-exhaustive naming vocabulary, but no species identity, landmark inventory, connectivity, or landmark definitions.
In the \emph{Oracle} setting, the reference landmark names and definitions are provided, but connectivity, coordinates, and placement statuses must still be predicted.
Comparing these settings helps separate predicting \emph{what} to represent from determining \emph{where} to place it.
For conventional keypoint estimators, we also consider a \emph{Fixed-17} setting using the 17 AP-10K landmark classes across all animals.

\subsection{Benchmark}
\label{sec:benchmark}

We introduce \textbf{VerteSkel}, an expert-adjudicated benchmark for open-schema skeleton construction across diverse vertebrate anatomy.
It contains 100 images from iNaturalist~\cite{van2018inaturalist}, representing distinct vertebrate taxa across 91 families, 45 orders, and ten body plans: 45 mammals, 25 birds, 12 reptiles, 12 fish, and 6 amphibians.
The images feature varied poses, viewpoints, occlusions, and imaging conditions, with one animal per image.
Three annotators independently annotate each image using shared anatomical guidelines, followed by expert adjudication; OSKA predictions are never used to construct the references.
VerteSkel prioritizes anatomical and taxonomic diversity over multiple instances of the same species and is used exclusively for evaluation, without a training split.
Each reference contains an image-specific skeleton with landmarks from 41 anatomical classes, their connectivity, coordinates where locatable, and placement statuses.
Of the 1{,}960 annotated landmarks, 827 are visible, 773 are inferred from indirect evidence, and 360 are not locatable.
The distinction reflects increasing ambiguity: the median pairwise annotation distance for joints rises from 0.036 for visible landmarks to 0.081 for inferred landmarks, normalized by animal scale (\cref{supp:benchmark}).

\subsection{Evaluation Protocol}
\label{sec:metrics}

We evaluate landmark localization, variable-length structures, anatomical connectivity, and unsupported placements.
Predicted landmark names are mapped to benchmark classes through a deterministic procedure, shared by all methods and conditioned on body plan and morphological traits, not coordinates (\cref{supp:metrics}).
For locatable joints and terminals, we report \emph{coverage} (recall) and \emph{fidelity} (precision), using a distance threshold of 0.05 times the animal scale, defined as the square root of the reference landmark bounding-box area.
Joint coverage is further separated into visible (Vis.) and hidden (Hid.) landmarks, where hidden denotes inferred references.
For variable-length chains, we use order-preserving curve alignment, allowing predictions and references to have different numbers of samples.
We evaluate connectivity through edge F1 after matching anatomical classes and contracting chain samples to their anchors.
%
% This measures the correctness of matched anatomical connections, rather than complete recovery of the predicted landmark inventory.
% 
% Predictions without valid class correspondence are excluded from localization matching.
Exact inventory equality can penalize valid differences in anatomical naming and sampling density along curved chains, motivating correspondence-based evaluation.
Together, landmark matching, curve alignment, and contracted edge F1 assess the recovery of reference anatomy, variable-length structures, and connectivity among corresponding landmarks.
In the Open setting, omitted locatable landmarks reduce coverage, while predictions mapped to anatomically inapplicable classes lower fidelity.
Predictions without valid class correspondence are excluded from localization matching, so the protocol does not exhaustively penalize unmatched extra anatomy.
Finally, reference landmarks marked \emph{not locatable} are excluded from localization scoring, and we separately report the percentage assigned coordinates (Unloc.).
This measures unsupported placements for anatomically applicable but unlocatable landmarks, rather than all possible false-positive predictions.

\section{A Diagnosis of VLMs}
%\section{Knowing Is Not Locating: A Diagnosis of VLMs}
\label{sec:diagnosis}
% Diagnosis chart (Sec. 4). All values are copied from Table 1 (Oracle setting);
% update both together. Colors follow a colorblind-validated categorical order.
\definecolor{vizBlue}{HTML}{2A78D6}
\definecolor{vizOrange}{HTML}{EB6834}
\definecolor{vizAqua}{HTML}{1BAF7A}
\definecolor{vizInk}{HTML}{0B0B0B}
\definecolor{vizInkTwo}{HTML}{52514E}
\definecolor{vizGrid}{HTML}{E1E0D9}
\definecolor{vizAxis}{HTML}{C3C2B7}
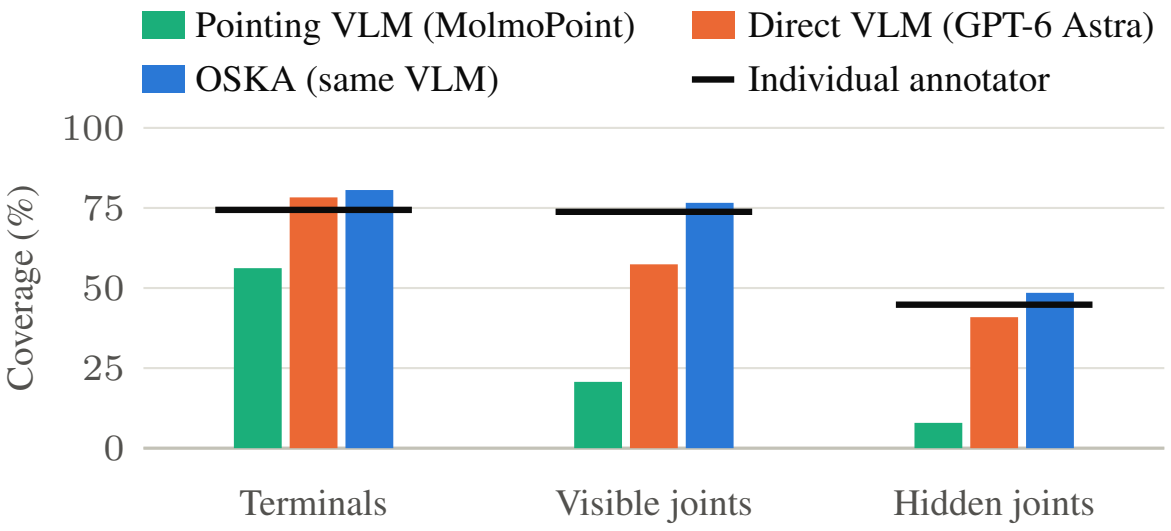
\begin{figure}[t]
\centering
\begin{tikzpicture}
\begin{axis}[
    width=\linewidth, height=3.7cm,
    ybar=1.5pt, bar width=9pt,
    ymin=0, ymax=100, ytick={0,25,50,75,100},
    xmin=0.5, xmax=3.5,
    xtick={1,2,3},
    xticklabels={Terminals, Visible joints, Hidden joints},
    axis x line*=bottom, axis y line*=left,
    x axis line style={draw=vizAxis, line width=0.6pt},
    y axis line style={draw=none},
    ymajorgrids, major grid style={draw=vizGrid, line width=0.4pt},
    tick style={draw=none},
    tick label style={font=\scriptsize, text=vizInkTwo},
    ylabel={Coverage (\%)},
    ylabel style={font=\scriptsize, text=vizInkTwo},
    ylabel shift=-3pt,
    legend style={font=\scriptsize, text=vizInk, draw=none, fill=none,
                  at={(0.5,1.02)}, anchor=south, legend columns=2,
                  /tikz/every even column/.append style={column sep=8pt}},
    legend cell align=left,
    legend image code/.code={\draw[#1, draw=none] (0cm,-0.07cm) rectangle (0.28cm,0.11cm);},
]
\addplot[fill=vizAqua, draw=none] coordinates {(1,56.2) (2,20.7) (3,7.9)};
\addlegendentry{Pointing VLM (MolmoPoint)}
\addplot[fill=vizOrange, draw=none] coordinates {(1,78.3) (2,57.4) (3,40.9)};
\addlegendentry{Direct VLM (GPT-6 Astra)}
\addplot[fill=vizBlue, draw=none] coordinates {(1,80.6) (2,76.6) (3,48.5)};
\addlegendentry{OSKA (same VLM)}
\addlegendimage{legend image code/.code={\draw[vizInk, line width=1.2pt] (0cm,0.02cm) -- (0.28cm,0.02cm);}}
\addlegendentry{Individual annotator}
% Annotator agreement drawn as a reference level spanning each group.
\draw[vizInk, line width=1.2pt] ([xshift=-18.5pt]axis cs:1,74.4) -- ([xshift=18.5pt]axis cs:1,74.4);
\draw[vizInk, line width=1.2pt] ([xshift=-18.5pt]axis cs:2,73.8) -- ([xshift=18.5pt]axis cs:2,73.8);
\draw[vizInk, line width=1.2pt] ([xshift=-18.5pt]axis cs:3,44.8) -- ([xshift=18.5pt]axis cs:3,44.8);
\end{axis}
\end{tikzpicture}
\vspace{-2mm}
\caption{
%\textbf{Knowing is not locating.}
\textbf{A diagnosis of VLMs.}
Coverage given the Oracle landmark list. 
Direct VLM prediction is comparable to an individual annotator on terminals but misses many joints, including visible ones.
In comparison, OSKA (same VLM) improves joint grounding, while hidden joints remain difficult for all.
% \JD{move to sec.4}
}
\label{fig:diagnosis}
\vspace{-3mm}
\end{figure}

% VLMs can recognize anatomical structures across diverse animals, but can they accurately localize them?
% 
% To investigate this, we evaluate three VLM-based predictors in the Oracle setting, where the reference landmark inventory and definitions are provided.
We assess VLM localization separately from landmark-inventory prediction in the Oracle setting, where reference landmark names and definitions are provided.
\emph{Direct prediction} prompts GPT-6 Astra once to return all landmark coordinates, while \emph{single prompt} uses the same model with OSKA's instructions consolidated into one prompt.
We also evaluate MolmoPoint~\cite{clark2026molmopoint}, which is queried separately for each landmark, and compare against individual annotators scored against the adjudicated reference (\cref{fig:diagnosis,tab:benchmark_main}).

\noindent\textbf{Endpoints are easier than joints.}
Direct prediction covers 78.3\% of terminals but only 48.4\% of joints, with a similar disparity for MolmoPoint and individual annotators.
Unlike distinctive endpoints such as paws or tail tips, intermediate joints require reasoning about the surrounding anatomical structure.

\noindent\textbf{Visible joints remain challenging.}
Direct prediction covers only 57.4\% of visible joints, compared with 73.8\% for individual annotators.
Hidden joints are difficult for both, indicating that occlusion alone cannot explain the localization errors.

\noindent\textbf{Direct predictions often lack visual support.}
Direct prediction assigns coordinates to 60.6\% of landmarks judged not locatable, while a single prompt incorporating OSKA's instructions still places 16.1\% (\cref{tab:design_ablation}).
These predictions may be anatomically plausible but are not sufficiently supported by image evidence.

Together, these findings reveal a grounding bottleneck even when the target anatomy is specified.
Moreover, they motivate OSKA's approach, i.e., first determine the anatomical structure, then ground landmarks individually using local visual evidence and previously established connections, while withholding coordinates when the evidence is insufficient.

\section{OSKA}
\label{sec:method}
\begin{figure*}[t]
    \centering
    \includegraphics[width=\textwidth]{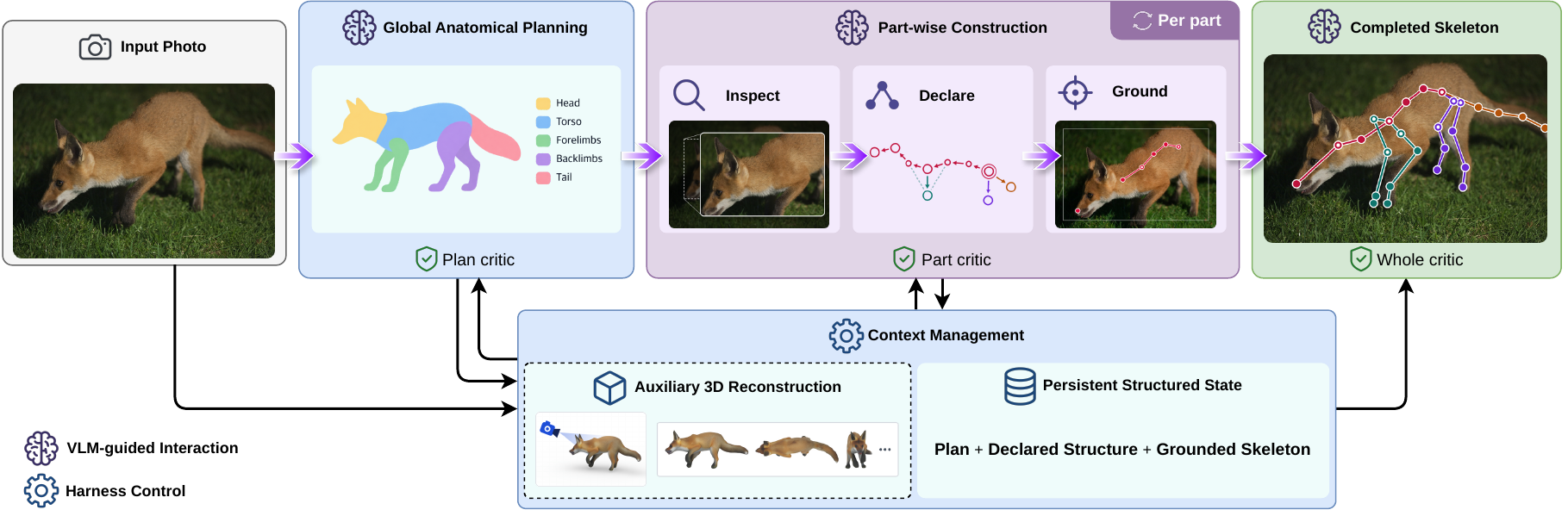}
    \caption{
    \textbf{Overview of OSKA.}
    A VLM plans anatomical parts and iteratively inspects each part, declares its landmarks and connections, and grounds them using visual evidence.
    Independent VLM critics provide bounded feedback at the plan, part, and whole-skeleton levels.
    The framework orchestrates tool execution, structural validation, and persistent state updates, while auxiliary 3D views provide optional evidence for occluded anatomy.
    }
    \label{fig:method}
    \vspace{-3mm}
\end{figure*}

OSKA constructs anatomical skeletons by separating the prediction of their structure from the localization of individual landmarks (\cref{fig:method}).
It uses a pretrained VLM without task-specific training and follows the same procedure in the Open and Oracle settings, differing only in whether an instance-specific specification $\mathcal{Q}$ of landmark names and definitions is provided.
Construction proceeds through anatomical planning, part-wise landmark declaration, and progressive grounding, with intermediate decisions maintained in a persistent workspace $\mathcal{X}$.
The VLM makes anatomical and visual judgments, while the framework manages the construction process, validates structural decisions, and handles coordinate transformations (\cref{supp:agent}).

\subsection{Structure Before Coordinates}
\label{sec:method_structure}

\noindent\textbf{Global anatomical planning.}
Given an image $I$, the agent first identifies the animal's body plan, orientation, and main anatomical parts, including the axial structure and appendages.
It produces an ordered plan $\mathcal{P}=(P_1,\ldots,P_M)$ specifying which parts to construct and their coverage, without yet determining individual landmarks or coordinates.
The axial structure is constructed first to establish attachment points for subsequent appendages, while bilateral parts are grouped to preserve their correspondence.
In the Oracle setting, the provided landmarks are assigned to the relevant parts or marked inapplicable.

\noindent\textbf{Part-wise landmark declaration.}
For each part $P_m$, the agent inspects the corresponding image region and determines its landmarks and parent-child connections $D_m$.
This allows the representation to adapt to the depicted anatomy, including the number of samples needed along curved structures such as tails and necks.
The construction follows three successive stages:
\begin{align}
\mathcal{P} &\sim p_\theta(\mathcal{P}\mid I,\mathcal{Q},\mathcal{O}^{\mathrm{plan}}), \nonumber\\
D_m &\sim p_\theta(D_m\mid I,\mathcal{Q},\mathcal{P},\mathcal{S}_{m-1},\mathcal{O}^{\mathrm{decl}}_m), \label{eq:hierarchy}\\
z_{m,i} &\sim p_\theta(z_{m,i}\mid I,\mathcal{Q},D_m,\mathcal{S}_{m,i-1},\mathcal{O}_{m,i}), \nonumber
\end{align}
where $p_\theta$ denotes the pretrained VLM, $\mathcal{O}$ represents observations collected at each stage, and $\mathcal{S}_{m-1}$ is the skeleton constructed from previous parts.
The state $\mathcal{S}_{m,i-1}$ additionally includes landmarks already resolved within the current part, while $z_{m,i}$ specifies the placement decision for landmark $i$, including its coordinate, status, and supporting evidence.
Thus, each landmark is grounded in the previously constructed skeleton rather than predicted independently.

\subsection{Progressive Landmark Grounding}
\label{sec:method_grounding}

\noindent\textbf{Describe-pick-place.}
Knowing which landmark to predict does not necessarily reveal its image location, especially for intermediate joints that lack distinctive visual features.
Following the distinction between describing a target and locating it~\cite{rusanovsky2026talkingpoints}, OSKA grounds each declared landmark through three steps.
First, the agent \emph{describes} the landmark and the expected visual evidence without committing to a coordinate.
It then \emph{picks} a location by inspecting the image through crops and zoomed views, using previously placed landmarks as spatial context.
Finally, it \emph{places} the landmark with its coordinate, status, and supporting evidence, or withholds its coordinate when the evidence is insufficient.
The framework transforms coordinates from local crops to the original image and records each decision in $\mathcal{X}$, allowing subsequent predictions to use the actual locations of previously grounded landmarks.

\noindent\textbf{Occlusion-aware placement.}
Within each part, visible landmarks are grounded before occluded ones.
For hidden landmarks, OSKA considers anatomical connectivity, neighboring landmarks, pose, and bilateral symmetry to determine whether a location can be inferred.
Such placements are marked \emph{inferred}, while landmarks without sufficient image evidence are pruned.
This distinction matters most for far-side appendages, whose existence may be anatomically certain even when their image locations are ambiguous.

\noindent\textbf{Structural verification.}
Independent VLM critics check the construction at three levels: the global plan, individual parts, and the complete skeleton.
They identify missing or duplicated structures, incorrect attachments, and inconsistent anatomical relationships.
Each review allows at most one correction, avoiding open-ended refinement loops.
The critics operate on the relevant image evidence and structured state rather than the agent's previous dialogue, and completed dialogues are discarded between stages to keep the context bounded~\cite{sun2026context}.

\begin{table*}[t]
\centering
\caption{
\textbf{Results on our VerteSkel benchmark} (\%).
    Coverage and fidelity use a normalized threshold of 0.05; edge F1 measures class-matched connectivity after chain contraction.
    Fixed-17 uses AP-10K landmarks; Oracle provides reference names and definitions; Open does not.
    Animal/Specific denotes generic/species-specific prompts; dashes denote unsupported outputs.
    $^*$ Single-prompt Open omits appendages in 13 of 96 completed responses; two further runs exhaust the output limit and are scored empty.
    $^\dagger$ Human scores measure agreement with the partly shared adjudicated reference, not an independent ceiling.
    \textbf{Bold} and \underline{underline} denote the best and second-best results, excluding humans.
}
\label{tab:benchmark_main}
\small
\setlength{\tabcolsep}{5.2pt}
\begin{tabular}{@{}lllccccccccc@{}}
\toprule
\multirow{2}{*}{Method}
& \multirow{2}{*}{Schema}
& \multirow{2}{*}{\shortstack{Category\\Prompt}}
& \multicolumn{4}{c}{Joints}
& \multicolumn{2}{c}{Terminals}
& \multicolumn{2}{c}{Segments}
& Structure \\
\cmidrule(lr){4-7}
\cmidrule(lr){8-9}
\cmidrule(lr){10-11}
\cmidrule(lr){12-12}
& &
& \shortstack{All\\Cov.$\uparrow$}
& \shortstack{Vis.\\Cov.$\uparrow$}
& \shortstack{Hid.\\Cov.$\uparrow$}
& Fid.$\uparrow$
& Cov.$\uparrow$
& Fid.$\uparrow$
& Cov.$\uparrow$
& Fid.$\uparrow$
& \shortstack{Edge\\F1$\uparrow$} \\
\midrule
\multirow{2}{*}{X-Pose~\cite{yang2024xpose}}       & Fixed-17 & Animal   & 16.1 & 25.4 & 8.4 & 21.8 & 32.2 & 49.1 & 41.8  & 46.5  & --  \\
             & Fixed-17 & Specific & 11.8 & 20.4 & 4.8 & 16.0 & 29.5 & 45.0 & 28.3  & 31.6  & --  \\
\multirow{2}{*}{Rex-Omni~\cite{jiang2026rexomni}}     & Fixed-17 & Animal   & 9.2 & 14.1 & 5.1 & 13.9 & 29.1 & 49.3 & 28.8  & 33.4  & --  \\
             & Fixed-17 & Specific & 9.8 & 15.0 & 5.5 & 14.9 & 28.3 & 47.7 & 28.6  & 34.8  & --  \\
GKDT-H~\cite{lu2026gkdt}       & Oracle   & None     & 19.3 & 32.2 & 8.7 & 19.3 & 37.2 & 37.2 & --  & --  & --  \\
% Talking Points & Oracle   & None     & TBD & TBD & TBD & TBD & TBD & TBD & --  & --  & --  \\
MolmoPoint~\cite{clark2026molmopoint}   & Oracle   & None     & 13.7 & 20.7 & 7.9 & 13.7 & 56.2 & 56.6 & --  & --  & --  \\
GPT-6 Astra (direct)  & Oracle   & None     & 48.4 & 57.4 & 40.9 & 49.3 & \underline{78.3} & 79.5 & -- & -- & -- \\
GPT-6 Astra (direct)  & Open     & None     & 47.2 & 57.1 & 39.1 & 48.3 & 74.8 & 76.6 & 82.1 & 81.1 & 96.3 \\
\midrule
Single prompt$^{*}$  & Open     & None     & 48.4 & 61.1 & 37.9 & 55.9 & 67.8 & 82.2 & 79.8 & 78.2 & 91.1  \\
OSKA (ours)  & Oracle   & None     & \textbf{61.2} & \textbf{76.6} & \textbf{48.5} & \textbf{64.7} & \textbf{80.6} & \textbf{87.4} & \underline{82.5} & \underline{81.2} & \textbf{99.2} \\
OSKA (ours)  & Open     & None     & \underline{58.7} & \underline{75.9} & \underline{44.5} & \underline{63.1} & 77.9 & \underline{82.7} & \textbf{83.5} & \textbf{81.7} & \underline{98.0} \\
\midrule
\textcolor{gray}{Human annotator$^\dagger$} & \textcolor{gray}{--} & \textcolor{gray}{--} & \textcolor{gray}{57.9} & \textcolor{gray}{73.8} & \textcolor{gray}{44.8} & \textcolor{gray}{60.9} & \textcolor{gray}{74.4} & \textcolor{gray}{77.1} & \textcolor{gray}{83.9} & \textcolor{gray}{82.0} & \textcolor{gray}{97.8} \\
\bottomrule
\end{tabular}
\vspace{-3mm}
\end{table*}

\subsection{Auxiliary 3D Reasoning}
\label{sec:method_3d}

For occluded or far-side anatomy, image evidence alone may not determine the location of a landmark.
OSKA therefore optionally uses single-image 3D reconstruction to provide additional geometric hypotheses.
The animal is segmented using SAM~3~\cite{carion2026sam} and reconstructed with SAM~3D Objects~\cite{chen2026sam3d}, producing a textured mesh aligned with the input photograph.
Using estimated anatomical axes, the framework renders six orthographic views that expose the animal's depth and bilateral structure.
Candidate landmarks can be inferred by intersecting rays from the original and auxiliary views, or by reflecting a visible landmark across the estimated symmetry plane.
These geometric operations are performed numerically, while the VLM evaluates their anatomical plausibility.
Since monocular reconstruction may distort or hallucinate occluded anatomy, 3D predictions remain auxiliary: they do not determine the landmark inventory, and the agent can still withhold unsupported coordinates (\cref{supp:3d}).

\section{Experiments}
\label{sec:experiments}

\subsection{Experimental Setup}
\label{sec:setup}

\noindent\textbf{Implementation.}
Unless noted, OSKA uses GPT-6 Astra~\cite{openai2026gpt6} (\texttt{openai/gpt-6-astra}) as its backbone, with SAM~3~\cite{carion2026sam} and SAM~3D Objects~\cite{chen2026sam3d} providing auxiliary 3D reasoning.
All methods receive the original-resolution image without ground-truth boxes or species labels; only the species-specific Fixed-17 variants receive species prompts.
Open and Oracle runs use the same architecture, tools, and budgets.
We report one run per image without fine-tuning (development protocol in \cref{supp:setup}).

\noindent\textbf{Baselines.}
We evaluate methods under three settings with different levels of anatomical information.
In the \emph{Open} setting, direct GPT-6 Astra and a single-prompt variant using OSKA's consolidated instructions predict the landmark inventory, connectivity, coordinates, and placement statuses in one call.
In the \emph{Oracle} setting, GKDT-H~\cite{lu2026gkdt} (one pass), MolmoPoint-8B~\cite{clark2026molmopoint} (one query per landmark), and direct GPT-6 Astra (one call) receive the reference landmark names and definitions.
Finally, X-Pose~\cite{yang2024xpose} and Rex-Omni~\cite{jiang2026rexomni} use the fixed AP-10K landmark vocabulary (\emph{Fixed-17}), with generic or species-specific prompts.
These comparisons follow each method's supported interface and do not equalize model capacity, inference budget, or anatomical information.

\subsection{Open-Schema Skeleton Construction}
\label{sec:main_results}

\noindent\textbf{Constructing skeletons without predefined landmarks.}
\cref{tab:benchmark_main} compares OSKA against existing methods on VerteSkel.
In the Open setting, OSKA achieves 58.7\% joint coverage, compared with 47.2\% for direct prediction and 48.4\% for the single-prompt baseline, while also improving localization fidelity.
The largest improvement occurs on visible joints, whereas terminal and segment coverage change comparatively little.
This pattern is consistent with the grounding diagnosis in \cref{sec:diagnosis}, i.e., the central difficulty of direct prediction lies in locating articulations rather than identifying distinctive endpoints.

\noindent\textbf{Completeness of skeleton construction.}
The single-prompt baseline produces only the axial skeleton in 13 cases, despite identifying the omitted appendages in its body-plan description, while two additional responses exhaust the output limit.
Neither direct Open prediction nor OSKA exhibits this failure mode.
%
%These results highlight a challenge of one-pass structured generation: identifying the relevant anatomy does not guarantee that the complete skeleton will be constructed.
%
This failure shows that recognizing the relevant anatomy does not guarantee its complete representation in a single generated skeleton.

\noindent\textbf{Comparison with conventional pose estimation.}
Fixed-17 methods cover at most 16.1\% of joints,
since their predefined vocabulary excludes many relevant articulations.
%
%since their predefined vocabulary excludes many relevant articulations and intermediate chain samples.
%
Even when provided with the reference landmark definitions, GKDT-H reaches only 19.3\% joint coverage.
%
% These results illustrate the limitations of conventional localization methods for anatomically diverse animals, although the methods differ in their output vocabularies and available information.
The Fixed-17 results primarily reflect restrictions of the predefined vocabulary, while differences in model capacity and available anatomical information prevent a controlled comparison of localization accuracy.

\noindent\textbf{Open versus Oracle.}
Providing OSKA with the reference landmark inventory increases joint coverage from 58.7\% to 61.2\%, while segment coverage and class-matched edge F1 change little.
The small gap suggests that OSKA recovers much of the reference anatomy without supplied landmark definitions, although these correspondence-based metrics do not establish exhaustive inventory correctness.
Hidden-joint coverage shows a larger difference, reflecting the remaining difficulty of grounding occluded anatomy.

\noindent\textbf{Agreement with human annotators.}
OSKA Open achieves joint coverage comparable to an individual annotator (58.7\% versus 57.9\%) when evaluated against the adjudicated reference.
%
%with both performing substantially better on visible than hidden joints.
%
%Since individual annotations contribute to the adjudicated reference, this comparison measures agreement rather than establishing a human performance ceiling.
%
However, individual annotations contribute to this reference, so the comparison measures agreement rather than establishing a human performance ceiling.

Image-bootstrap confidence intervals, anatomical subset breakdowns, and further discussion of human agreement are provided in \cref{supp:analysis}.

\subsection{From Anatomical Knowledge to Accurate Grounding}
\label{sec:ablations}

%We next examine why OSKA improves landmark localization.
%
To isolate localization from landmark-inventory prediction, we analyze OSKA in the Oracle setting, where all methods receive the same reference landmark definitions.

\begin{table}[t]
\centering
\caption{
\textbf{From knowing to locating} (Oracle, GPT-6 Astra, \%).
Direct and single prompt use one VLM call; the latter consolidates OSKA's instructions.
Far-side AUC spans thresholds 0--0.2; Unloc. denotes unlocatable references assigned coordinates.
\textbf{Bold} and \underline{underline} denote the best and second-best results.
}
\label{tab:design_ablation}
\small
\setlength{\tabcolsep}{3.5pt}
\begin{tabular}{@{}lcccc@{}}
\toprule
Metric
& Direct
& \shortstack{Single\\prompt}
& \shortstack{Agent\\w/o 3D}
& \shortstack{Full\\agent} \\
\midrule
Joint Cov.$\uparrow$        & 48.4 & 55.2 & \textbf{61.7} & \underline{61.2} \\
Joint Fid.$\uparrow$        & 49.3 & 57.9 & \textbf{65.3} & \underline{64.7} \\
Hid.\ Joint Cov.$\uparrow$  & 40.9 & 42.0 & \underline{47.4} & \textbf{48.5} \\
Far-side Hid.\ AUC$\uparrow$ & 51.1  & 51.0 & \underline{52.4} & \textbf{58.1} \\
Terminal Fid.$\uparrow$     & 79.5 & 84.6 & \underline{86.0} & \textbf{87.4} \\
\midrule
Unloc.\ placed$\downarrow$  & 60.6   & \underline{16.1} & \textbf{5.3} & 20.0 \\
\bottomrule
\end{tabular}
\vspace{-3mm}
\end{table}

\noindent\textbf{Progressive grounding.}
\cref{tab:design_ablation} compares direct VLM prediction with increasingly structured inference.
A single prompt improves over direct prediction, but hierarchical 2D construction produces a larger gain, raising joint coverage from 48.4\% to 61.7\% while reducing unsupported placements from 60.6\% to 5.3\%.
This suggests that incremental visual inspection and placement contribute beyond the instructions supplied in a single prompt.

\noindent\textbf{Auxiliary 3D reasoning.}
Auxiliary 3D reconstruction improves far-side hidden-joint AUC from 52.4\% to 58.1\%, but does not improve overall joint coverage and increases unsupported placements from 5.3\% to 20.0\%.
The reconstructed geometry can therefore assist the localization of occluded joints while encouraging some placements that lack sufficient image evidence.
Therefore, we view 3D reasoning as targeted assistance for difficult far-side joints rather than a uniform improvement (\cref{supp:analysis}).

\begin{table}[t]
\centering
\caption{
\textbf{Component ablations} (Oracle, \%): whole-skeleton instead of part-wise generation, and no looking tools.
\textbf{Bold} and \underline{underline} denote the best and second-best results.
}
\label{tab:component_ablation}
\small
\setlength{\tabcolsep}{3pt}
\begin{tabular}{@{}lccccc@{}}
\toprule
Method
& \shortstack{Joint\\Cov.$\uparrow$}
& \shortstack{Joint\\Fid.$\uparrow$}
& \shortstack{Hid.\ Joint\\Cov.$\uparrow$}
& \shortstack{Segment\\Cov.$\uparrow$}
& \shortstack{Edge\\F1$\uparrow$} \\
\midrule
Whole skeleton & \underline{59.0} & \underline{62.8} & 44.9 & 82.4 & 98.8 \\
No look        & 57.6 & 60.4 & \underline{45.2} & \textbf{86.6} & \textbf{99.3} \\
Full agent     & \textbf{61.2} & \textbf{64.7} & \textbf{48.5} & \underline{82.5} & \underline{99.2} \\
\bottomrule
\end{tabular}
\end{table}

\noindent\textbf{Component ablations.}
\cref{tab:component_ablation} examines part-wise construction and local image inspection.
Generating the whole skeleton at once reduces joint coverage from 61.2\% to 59.0\%, while removing looking tools reduces it to 57.6\%.
These results support the benefits of anatomical decomposition and repeated visual inspection for joint localization.
However, removing looking tools increases segment coverage from 82.5\% to 86.6\%, indicating that their effects differ across landmark types.

\subsection{Generalization and Qualitative Results}
\label{sec:qualitative}

\begin{figure*}[t]
    \centering
    \includegraphics[width=0.95\textwidth]{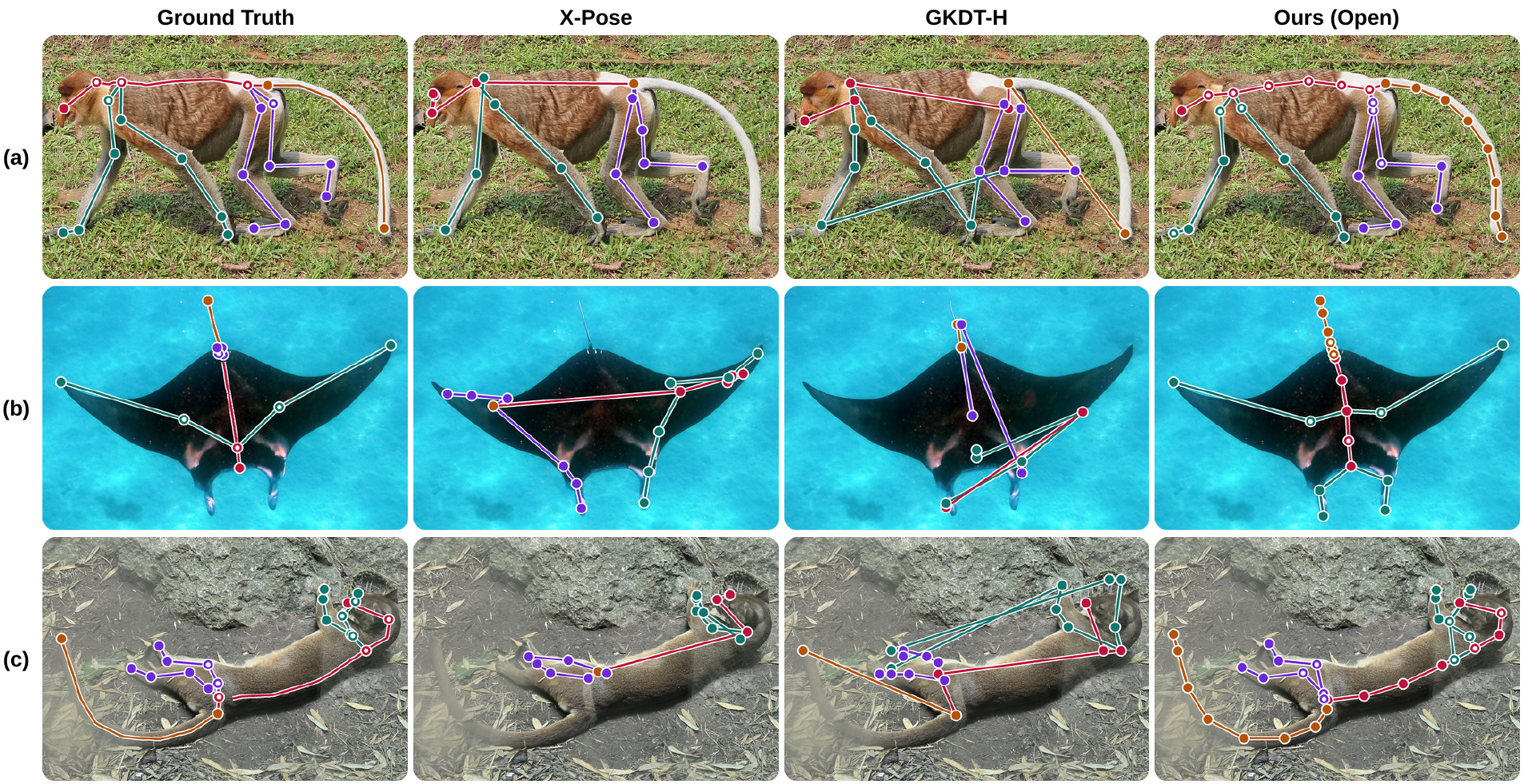}
    \caption{
    \textbf{Qualitative comparison.}
    Ground truth, X-Pose (Fixed-17), GKDT-H (Oracle), and OSKA (Open) on (a) a common body plan, (b) anatomy that defies fixed keypoint schemas, and (c) a case that requires precise grounding.
    OSKA builds instance-specific skeletons, including sampled tail and fin chains, without a predefined layout.
    Zoom in for details.
    }
    \label{fig:qualitative}
    \vspace{-3mm}
\end{figure*}

\begin{table}[t]
\centering
\caption{
\textbf{Backbones} (Open, \%), using identical prompts, tools, and budgets.
Completed measures procedural termination; all outputs are scored.
Cost is API cost per image (\cref{supp:setup}).
}
\label{tab:backbone_ablation}
\small
\setlength{\tabcolsep}{4pt}
\begin{tabular}{@{}lcccc@{}}
\toprule
Metric
& \shortstack{GPT-6\\Astra}
& \shortstack{GPT-6.1\\Sol}
& \shortstack{GPT-6.1\\Terra}
& \shortstack{Claude\\Opus 5.5} \\
\midrule
Completed$\uparrow$       & 99.0 & 100.0 & 93.0 & 100.0 \\
Cost / image (\$)$\downarrow$ & 2.49 & 0.30 & 0.14 & 1.73 \\
\midrule
Joint Cov.$\uparrow$      & 58.7 & 57.3 & 50.9 & 52.3 \\
Terminal Cov.$\uparrow$   & 77.9 & 77.5 & 74.4 & 78.3 \\
Segment Cov.$\uparrow$    & 83.5 & 85.1 & 81.4 & 79.0 \\
Edge F1$\uparrow$         & 98.0 & 96.9 & 96.3 & 96.7 \\
\bottomrule
\end{tabular}
\vspace{-3mm}
\end{table}

\noindent\textbf{Different VLM backbones.}
\cref{tab:backbone_ablation} compares GPT-6 family models and Claude Opus 5.5~\cite{openai2026gpt6, anthropic2026opus55} under identical prompts, tools, and budgets.
%
% Joint coverage ranges from 50.9\% to 58.7\%, while class-matched edge F1 remains between 96.3\% and 98.0\%.
%
%This suggests that OSKA produces consistent anatomical connections across different backbones, although localization accuracy depends more strongly on the underlying model.
%
% These results suggest that OSKA maintains consistent connectivity among matched landmarks across different backbones, although localization accuracy varies with the underlying model.
%
% Notably, GPT-6.1 Sol approaches Astra's joint coverage at approximately one-eighth of the inference cost.
%
% Localization accuracy varies with the backbone, while GPT-6.1 Sol approaches Astra's joint coverage at approximately one-eighth of the inference cost.
%
Joint coverage varies across backbones, while class-matched edge F1 remains consistently high.
This distinction further indicates that landmark localization relies on capabilities independent of recovering connectivity among matched structures, and accurate connectivity does not guarantee accurate localization.
GPT-6.1 Sol approaches Astra's joint coverage at approximately one-eighth of the inference cost.

\noindent\textbf{Conventional keypoint localization.}
% On 200 single-animal AP-10K~\cite{yu2021ap10k} images with the standard 17-keypoint schema, OSKA achieves 53.0 AR, compared with 57.9 for X-Pose, 48.2 for Rex-Omni, and 20.8 for MolmoPoint (\cref{supp:ap10k}).
%
%X-Pose and Rex-Omni are trained on AP-10K, while OSKA requires no task-specific training.
%
% While X-Pose and Rex-Omni are trained on AP-10K, OSKA achieves competitive performance without task-specific training.
On 200 AP-10K test images with the standard 17-keypoint schema (\cref{tab:ap10k_main}), OSKA achieves 53.0\% AR without task-specific keypoint training, approaching AP-10K-trained X-Pose (57.9\%) and outperforming Rex-Omni and MolmoPoint.
This experiment evaluates fixed-schema localization rather than open-schema construction; further protocol details and discussion are provided in \cref{supp:ap10k}.

\begin{table}[t]
\centering
\caption{
\textbf{AP-10K localization} on 200 test images (\%).
All methods use 17 keypoints; ID indicates AP-10K training exposure.
We report OKS-based AR and PCK@0.05.
\textbf{Bold} and \underline{underline} denote the best and second-best results.
}
\label{tab:ap10k_main}
\small
\setlength{\tabcolsep}{3pt}
\begin{tabular}{@{}lccccc@{}}
\toprule
Method & ID & AR$\uparrow$ & AR@0.5$\uparrow$ & AR@0.75$\uparrow$ & PCK@0.05$\uparrow$ \\
\midrule
X-Pose~\cite{yang2024xpose}         & $\checkmark$ & \textbf{57.9} & \textbf{94.0} & \textbf{58.0} & \textbf{59.5} \\
Rex-Omni~\cite{jiang2026rexomni}   & $\checkmark$ & 48.2 & 84.5 & 44.0 & 53.1 \\
MolmoPoint~\cite{clark2026molmopoint} & $\times$ & 20.8 & 66.5 & 6.0 & 35.1 \\
\midrule
OSKA (ours)                        & $\times$ & \underline{53.0} & \underline{91.5} & \underline{53.0} & \underline{54.9} \\
\bottomrule
\end{tabular}
\vspace{-3mm}
\end{table}

\noindent\textbf{Qualitative results.}
%
% These examples illustrate the importance of adapting both the skeletal representation and landmark locations to the depicted animal.
% \cref{fig:qualitative} shows OSKA following the proboscis monkey's curved tail, constructing the manta ray's axial and pectoral-fin anatomy without a fixed limb schema, and grounding the curled fossa's tail and limbs more accurately than the baselines.
\cref{fig:qualitative} illustrates two distinct challenges, i.e., selecting an appropriate anatomical representation and grounding its landmarks in the image.
For the proboscis monkey, OSKA represents both the limbs and the curved tail, whose intermediate samples are absent from the Fixed-17 representation.
For the manta ray, OSKA constructs an axial structure with paired pectoral-fin branches, adapting the skeleton to an anatomy that differs substantially from conventional articulated limbs.
For the curled fossa, differences also arise from localization: OSKA follows the tail curvature and limb positions more closely than the baselines, including the Oracle method supplied with landmark definitions.
These comparisons distinguish the representational limitations of predefined schemas from the difficulty of accurately grounding a specified anatomical structure.
\section{Conclusion}
\label{sec:conclusion}

We introduced open-schema skeleton construction, in which the anatomical landmark inventory, connectivity, image locations, and placement decisions are predicted rather than prescribed.
To evaluate this task, we developed VerteSkel, an expert-adjudicated benchmark covering 100 vertebrate species across ten body plans.
Our Oracle-setting diagnosis shows that specifying the target anatomy does not ensure accurate grounding: direct VLM prediction misses visible joints and assigns unsupported coordinates.
OSKA addresses this gap through part-wise construction and incremental grounding conditioned on previously placed landmarks, achieving reference agreement comparable to an individual annotator without task-specific training.

\noindent\textbf{Limitations.} OSKA depends on the grounding capabilities of its VLM backbone, particularly for occluded joints, while auxiliary 3D reasoning can introduce unsupported placements.
Sequential inference is also substantially more costly than feed-forward localization.
Future work could combine VLM-based anatomical planning with more efficient landmark grounding and extend open-schema construction to video to exploit temporal evidence for occluded anatomy.

%%%%%%%%% LLM USAGE STATEMENT (starts page 9, outside the 8-page limit)
% The main text is tuned to fill page 8 completely; \clearpage guarantees that the
% statement starts on page 9 even if the text above changes length.
% \pagebreak ends the last column without the \vfil that \clearpage adds, so under
% \flushbottom the final column of page 8 is set flush with the bottom margin.
% \pagebreak
% \clearpage
% \section*{LLM Usage Statement}
% ChatGPT was used to provide reviewer-style feedback on the manuscript and to assist with language editing, related-work preparation, experimental reporting, figures, and data-related documentation.
% Claude was used to restructure and rewrite the manuscript text and to divide it into the main paper and the supplementary material.
% AI tools were also used to generate portions of code and implementation, which were reviewed and approved by the authors.
% As part of the research itself, GPT-6 Astra, GPT-6.1 Sol, GPT-6.1 Terra, Claude Opus 5.5, and MolmoPoint serve as backbones of OSKA or as evaluated baselines.
% % , and SAM~3D Objects provides auxiliary 3D reconstructions (\cref{sec:method,sec:experiments}).
% The research ideas, hypotheses, scientific claims, and conclusions were developed by the authors.

{
    \small
    \bibliographystyle{ieeenat_fullname}
    \bibliography{main}

@String(CVPR= {IEEE Conf. Comput. Vis. Pattern Recog.})

@String(ICCV= {Int. Conf. Comput. Vis.})

@String(ECCV= {Eur. Conf. Comput. Vis.})

@String(NIPS= {Adv. Neural Inform. Process. Syst.})

@String(TOG= {ACM Trans. Graph.})

@String(ACMMM= {ACM Int. Conf. Multimedia})

@String(ACCV  = {ACCV})

@String(ICLR = {Int. Conf. Learn. Represent.})

@String(AAAI = {AAAI})

@String(WACV = {IEEE/CVF Winter Conf. Appl. Comput. Vis.})

@inproceedings{yang2024xpose,
  title={{X-Pose}: Detecting any keypoints},
  author={Yang, Jie and Zeng, Ailing and Zhang, Ruimao and Zhang, Lei},
  booktitle=ECCV,
  pages={249--268},
  year=2024,
  organization={Springer}
}

@inproceedings{lu2026gkdt,
  title={{GKDT}: General keypoint detection transformer},
  author={Lu, Changsheng and Chen, Yuxin and Gui, Haokun and Wang, Rong and Yang, Jie and Yang, Harry and van den Hengel, Anton and Jia, Jiaya},
  booktitle=ECCV,
  pages={185--204},
  year=2026,
  organization={Springer}
}

@inproceedings{jiang2026rexomni,
  title={Detect anything via next point prediction},
  author={Jiang, Qing and Huo, Junan and Chen, Xingyu and Xiong, Yuda and Zeng, Zhaoyang and Chen, Yihao and Ren, Tianhe and Yu, Junzhi and Zhang, Lei},
  booktitle=CVPR,
  pages={25472--25483},
  year=2026
}

@inproceedings{clark2026molmopoint,
  title={{MolmoPoint}: Better pointing for {VLMs} with grounding tokens},
  author={Clark, Christopher and Yang, Yue and Park, Jae Sung and Ma, Zixian and Zhang, Jieyu and Tripathi, Rohun and Salehi, Mohammadreza and Lee, Sangho and Anderson, Taira and Han, Winson and others},
  booktitle=ECCV,
  pages={665--684},
  year=2026,
  organization={Springer}
}

@inproceedings{rusanovsky2026talkingpoints,
  author         = {Rusanovsky, Matan and Malnick, Shimon and Avidan, Shai},
  title          = {{Talking Points}: Describing and Localizing Pixels},
  booktitle      = ICLR,
  year           = {2026},
  url            = {https://proceedings.iclr.cc/paper_files/paper/2026/hash/313f68091be2eca09f37abeb2c50a018-Abstract-Conference.html}
}

@inproceedings{shi2023capeformer,
  title={Matching is not enough: A two-stage framework for category-agnostic pose estimation},
  author={Shi, Min and Huang, Zihao and Ma, Xianzheng and Hu, Xiaowei and Cao, Zhiguo},
  booktitle=CVPR,
  pages={7308--7317},
  year=2023,
  organization={IEEE}
}

@inproceedings{nguyen2024escape,
  title={{ESCAPE}: Encoding super-keypoints for category-agnostic pose estimation},
  author={Nguyen, Khoi Duc and Li, Chen and Lee, Gim Hee},
  booktitle=CVPR,
  pages={23491--23500},
  year=2024,
  organization={IEEE}
}

@inproceedings{chen2024metapoint,
  title={Meta-point learning and refining for category-agnostic pose estimation},
  author={Chen, Junjie and Yan, Jiebin and Fang, Yuming and Niu, Li},
  booktitle=CVPR,
  pages={23534--23543},
  year=2024,
  organization={IEEE}
}

@inproceedings{yu2021ap10k,
  author         = {Yu, Hang and Xu, Yufei and Zhang, Jing and Zhao, Wei and Guan, Ziyu and Tao, Dacheng},
  title          = {{AP-10K}: A Benchmark for Animal Pose Estimation in the Wild},
  booktitle      = {Adv. Neural Inform. Process. Syst. Datasets and Benchmarks Track},
  year           = {2021},
  url            = {https://datasets-benchmarks-proceedings.neurips.cc/paper/2021/hash/903ce9225fca3e988c2af215d4e544d3-Abstract-round2.html}
}

@inproceedings{ng2022animal,
  title={{Animal Kingdom}: A large and diverse dataset for animal behavior understanding},
  author={Ng, Xun Long and Ong, Kian Eng and Zheng, Qichen and Ni, Yun and Yeo, Si Yong and Liu, Jun},
  booktitle=CVPR,
  pages={19001--19012},
  year=2022,
  organization={IEEE}
}

@article{yang2022apt,
  title={{APT-36K}: A large-scale benchmark for animal pose estimation and tracking},
  author={Yang, Yuxiang and Yang, Junjie and Xu, Yufei and Zhang, Jing and Lan, Long and Tao, Dacheng},
  journal=NIPS,
  volume={35},
  pages={17301--17313},
  year=2022
}

@article{jakab2018unsupervised,
  title={Unsupervised learning of object landmarks through conditional image generation},
  author={Jakab, Tomas and Gupta, Ankush and Bilen, Hakan and Vedaldi, Andrea},
  journal=NIPS,
  volume={31},
  year=2018
}

@inproceedings{tourani2024poseguided,
  title={Pose-guided self-training with two-stage clustering for unsupervised landmark discovery},
  author={Tourani, Siddharth and Alwheibi, Ahmed and Mahmood, Arif and Khan, Muhammad Haris},
  booktitle=CVPR,
  pages={23041--23051},
  year=2024,
  organization={IEEE}
}

@article{zhang2025unirig,
  author         = {Zhang, Jia-Peng and Pu, Cheng-Feng and Guo, Meng-Hao and Cao, Yan-Pei and Hu, Shi-Min},
  title          = {One model to rig them all: Diverse skeleton rigging with {UniRig}},
  journal        = {ACM Transactions on Graphics},
  year           = {2025},
  volume         = {44},
  number         = {4},
  articleno      = {123},
  pages          = {1--18},
  publisher      = {ACM, New York, NY, USA},
  doi            = {10.1145/3730930},
  url            = {https://doi.org/10.1145/3730930}
}

@inproceedings{guo2025animatable,
  title={{Make-It-Animatable}: An efficient framework for authoring animation-ready {3D} characters},
  author={Guo, Zhiyang and Xiang, Jinxu and Ma, Kai and Zhou, Wengang and Li, Houqiang and Zhang, Ran},
  booktitle=CVPR,
  pages={10783--10792},
  year=2025,
  organization={IEEE}
}

@inproceedings{yao2022react,
  author         = {Yao, Shunyu and Zhao, Jeffrey and Yu, Dian and Du, Nan and Shafran, Izhak and Narasimhan, Karthik and Cao, Yuan},
  title          = {{ReAct}: Synergizing Reasoning and Acting in Language Models},
  booktitle      = ICLR,
  year           = {2023},
  url            = {https://openreview.net/forum?id=WE_vluYUL-X}
}

@inproceedings{wu2024v,
  title={{V*}: Guided visual search as a core mechanism in multimodal {LLMs}},
  author={Wu, Penghao and Xie, Saining},
  booktitle=CVPR,
  pages={13084--13094},
  year=2024,
  organization={IEEE}
}

@article{hu2024sketchpad,
  title={Visual sketchpad: Sketching as a visual chain of thought for multimodal language models},
  author={Hu, Yushi and Shi, Weijia and Fu, Xingyu and Roth, Dan and Ostendorf, Mari and Zettlemoyer, Luke and Smith, Noah A and Krishna, Ranjay},
  journal=NIPS,
  volume={37},
  pages={139348--139379},
  year=2024
}

@article{madaan2023selfrefine,
  title={{Self-Refine}: Iterative refinement with self-feedback},
  author={Madaan, Aman and Tandon, Niket and Gupta, Prakhar and Hallinan, Skyler and Gao, Luyu and Wiegreffe, Sarah and Alon, Uri and Dziri, Nouha and Prabhumoye, Shrimai and Yang, Yiming and others},
  journal=NIPS,
  volume={36},
  pages={46534--46594},
  year=2023
}

@article{shinn2023reflexion,
  title={Reflexion: Language agents with verbal reinforcement learning},
  author={Shinn, Noah and Cassano, Federico and Gopinath, Ashwin and Narasimhan, Karthik and Yao, Shunyu},
  journal=NIPS,
  volume={36},
  pages={8634--8652},
  year=2023
}

@inproceedings{sun2026context,
  author         = {Sun, Weiwei and Lu, Miao and Ling, Zhan and Liu, Kang and Yao, Xuesong and Yang, Yiming and Chen, Jiecao},
  title          = {Scaling Long-Horizon Agent via Context Folding},
  booktitle      = {Int. Conf. Mach. Learn.},
  year           = {2026},
  volume         = {306},
  pages          = {116894--116910},
  series         = {Proceedings of Machine Learning Research},
  publisher      = {PMLR},
  url            = {https://proceedings.mlr.press/v306/sun26x.html}
}

@inproceedings{carion2026sam,
  author         = {Carion, Nicolas and Gustafson, Laura and Hu, Yuan-Ting and Debnath, Shoubhik and Hu, Ronghang and Suris Coll-Vinent, Didac and Ryali, Chaitanya and Alwala, Kalyan Vasudev and Khedr, Haitham and Huang, Andrew and Lei, Jie and Ma, Tengyu and Guo, Baishan and Kalla, Arpit and Marks, Markus and Greer, Joseph and Wang, Meng and Sun, Peize and R{\"a}dle, Roman and Afouras, Triantafyllos and Mavroudi, Effrosyni and Xu, Katherine and Wu, Tsung-Han and Zhou, Yu and Momeni, Liliane and Hazra, Rishi and Ding, Shuangrui and Vaze, Sagar and Porcher, Francois and Li, Feng and Li, Siyuan and Kamath, Aishwarya and Cheng, Ho Kei and Dollar, Piotr and Ravi, Nikhila and Saenko, Kate and Zhang, Pengchuan and Feichtenhofer, Christoph},
  title          = {{{SAM} 3: Segment Anything with Concepts}},
  booktitle      = ICLR,
  year           = {2026},
  url            = {https://proceedings.iclr.cc/paper_files/paper/2026/hash/e0982cbc81401df3430ee1ff780dc7a2-Abstract-Conference.html}
}

@inproceedings{chen2026sam3d,
  author         = {Chen, Xingyu and Chu, Fu-Jen and Gleize, Pierre and Liang, Kevin J. and Sax, Alexander and Tang, Hao and Wang, Weiyao and Guo, Michelle and Hardin, Thibaut and Li, Xiang and Lin, Aohan and Liu, Jia-Wei and Ma, Ziqi and Sagar, Anushka and Song, Bowen and Wang, Xiaodong and Yang, Jianing and Zhang, Bowen and Dollar, Piotr and Gkioxari, Georgia and Feiszli, Matt and Malik, Jitendra},
  title          = {{SAM 3D}: {3D}fy Anything in Images},
  booktitle      = CVPR,
  year           = {2026},
  pages          = {7220--7232},
  url            = {https://openaccess.thecvf.com/content/CVPR2026/html/Chen_SAM_3D_3Dfy_Anything_in_Images_CVPR_2026_paper.html}
}

@inproceedings{van2018inaturalist,
  title={The {iNaturalist} species classification and detection dataset},
  author={Van Horn, Grant and Mac Aodha, Oisin and Song, Yang and Cui, Yin and Sun, Chen and Shepard, Alex and Adam, Hartwig and Perona, Pietro and Belongie, Serge},
  booktitle=CVPR,
  pages={8769--8778},
  year=2018,
  organization={IEEE}
}

@inproceedings{xu2022pomnet,
  title={Pose for everything: Towards category-agnostic pose estimation},
  author={Xu, Lumin and Jin, Sheng and Zeng, Wang and Liu, Wentao and Qian, Chen and Ouyang, Wanli and Luo, Ping and Wang, Xiaogang},
  booktitle=ECCV,
  pages={398--416},
  year=2022,
  organization={Springer}
}

@inproceedings{hirschorn2024graphcape,
  title={A graph-based approach for category-agnostic pose estimation},
  author={Hirschorn, Or and Avidan, Shai},
  booktitle=ECCV,
  pages={469--485},
  year=2024,
  organization={Springer}
}

@inproceedings{rusanovsky2024capex,
  author         = {Rusanovsky, Matan and Hirschorn, Or and Avidan, Shai},
  title          = {{CapeX}: Category-agnostic pose estimation from textual point explanation},
  booktitle      = ICLR,
  year           = {2025},
  url            = {https://proceedings.iclr.cc/paper_files/paper/2025/hash/4f5aeaee95e528a0ec5040bfa2fe9303-Abstract-Conference.html}
}

@inproceedings{kim2025capellm,
  title={{CapeLLM}: Support-free category-agnostic pose estimation with multimodal large language models},
  author={Kim, Junho and Chung, Hyungjin and Kim, Byung-Hoon},
  booktitle=ICCV,
  pages={22889--22898},
  year=2025,
  organization={IEEE}
}

@inproceedings{rao2026gencape,
  author         = {Rao, Jiyong and Wang, Yu and Zhao, Shengjie},
  title          = {{GenCape}: Structure-Inductive Generative Modeling for Category-Agnostic Pose Estimation},
  booktitle      = ICLR,
  year           = {2026},
  url            = {https://proceedings.iclr.cc/paper_files/paper/2026/hash/bc7c9f0d6e9e6fea9b0d2ef8138ce153-Abstract-Conference.html}
}

@inproceedings{zhu2026capenext,
  title={{CapeNext}: Rethinking and refining dynamic support information for category-agnostic pose estimation},
  author={Zhu, Yu and Zeng, Dan and Li, Shuiwang and Zhao, Qijun and Shen, Qiaomu and Tang, Bo},
  booktitle=AAAI,
  volume={40},
  number={16},
  pages={13997--14004},
  year=2026
}

@inproceedings{aygun2024saor,
  title={{SAOR}: Single-view articulated object reconstruction},
  author={Aygun, Mehmet and Mac Aodha, Oisin},
  booktitle=CVPR,
  pages={10382--10391},
  year=2024
}

@inproceedings{yang2021lasr,
  author         = {Yang, Gengshan and Sun, Deqing and Jampani, Varun and Vlasic, Daniel and Cole, Forrester and Chang, Huiwen and Ramanan, Deva and Freeman, William T and Liu, Ce},
  title          = {{LASR}: Learning Articulated Shape Reconstruction From a Monocular Video},
  booktitle      = CVPR,
  year           = {2021},
  pages          = {15980--15989},
  url            = {https://openaccess.thecvf.com/content/CVPR2021/html/Yang_LASR_Learning_Articulated_Shape_Reconstruction_From_a_Monocular_Video_CVPR_2021_paper.html}
}

@inproceedings{wu2023magicpony,
  title={{MagicPony}: Learning articulated {3D} animals in the wild},
  author={Wu, Shangzhe and Li, Ruining and Jakab, Tomas and Rupprecht, Christian and Vedaldi, Andrea},
  booktitle=CVPR,
  pages={8792--8802},
  year=2023,
  organization={IEEE}
}

@article{peng2026unleashing,
  author         = {Peng, Duo and Zhang, Zhengbo and Hu, Ping and Ke, Qiuhong and Soh, De Wen and Bennamoun, Mohammed and Liu, Jun},
  title          = {Unleashing the Power of Text-to-Image Diffusion Models for Category-Agnostic Pose Estimation},
  journal        = {IEEE Transactions on Pattern Analysis and Machine Intelligence},
  year           = {2026},
  volume         = {48},
  number         = {5},
  pages          = {5195--5211},
  publisher      = {IEEE},
  doi            = {10.1109/TPAMI.2026.3651728},
  url            = {https://ieeexplore.ieee.org/abstract/document/11342303}
}

@article{mathis2018deeplabcut,
  title={{DeepLabCut}: Markerless pose estimation of user-defined body parts with deep learning},
  author={Mathis, Alexander and Mamidanna, Pranav and Cury, Kevin M and Abe, Taiga and Murthy, Venkatesh N and Mathis, Mackenzie Weygandt and Bethge, Matthias},
  journal={Nature Neuroscience},
  volume={21},
  number={9},
  pages={1281--1289},
  year={2018},
  publisher={Nature Publishing Group US, New York}
}

@article{pereira2022sleap,
  title={{SLEAP}: A deep learning system for multi-animal pose tracking},
  author={Pereira, Talmo D and Tabris, Nathaniel and Matsliah, Arie and Turner, David M and Li, Junyu and Ravindranath, Shruthi and Papadoyannis, Eleni S and Normand, Edna and Deutsch, David S and Wang, Z Yan and others},
  journal={Nature Methods},
  volume={19},
  number={4},
  pages={486--495},
  year={2022},
  publisher={Nature Publishing Group US, New York}
}

@inproceedings{lin2014coco,
  title={Microsoft {COCO}: Common objects in context},
  author={Lin, Tsung-Yi and Maire, Michael and Belongie, Serge and Hays, James and Perona, Pietro and Ramanan, Deva and Doll{\'a}r, Piotr and Zitnick, C Lawrence},
  booktitle=ECCV,
  pages={740--755},
  year=2014,
  organization={Springer}
}

@article{baran2007automatic,
  title={Automatic rigging and animation of {3D} characters},
  author={Baran, Ilya and Popovi{\'c}, Jovan},
  journal=TOG,
  volume={26},
  number={3},
  pages={72},
  year=2007,
  publisher={ACM, New York, NY, USA}
}

@article{shao2024visual,
  title={Visual {CoT}: Advancing multi-modal language models with a comprehensive dataset and benchmark for chain-of-thought reasoning},
  author={Shao, Hao and Qian, Shengju and Xiao, Han and Song, Guanglu and Zong, Zhuofan and Wang, Letian and Liu, Yu and Li, Hongsheng},
  journal=NIPS,
  volume={37},
  pages={8612--8642},
  year=2024
}

@article{ye2024superanimal,
  title={{SuperAnimal} pretrained pose estimation models for behavioral analysis},
  author={Ye, Shaokai and Filippova, Anastasiia and Lauer, Jessy and Schneider, Steffen and Vidal, Maxime and Qiu, Tian and Mathis, Alexander and Mathis, Mackenzie Weygandt},
  journal={Nature Communications},
  volume={15},
  number={1},
  pages={5165},
  year=2024,
  publisher={Nature Publishing Group UK, London}
}

@inproceedings{zeng2024towards,
  title={Towards labeling-free fine-grained animal pose estimation},
  author={Zeng, Dan and Zhu, Yu and Li, Shuiwang and Zhao, Qijun and Shen, Qiaomu and Tang, Bo},
  booktitle=ACMMM,
  pages={2545--2553},
  year=2024
}

@misc{openai2026gpt6,
  author       = {{OpenAI}},
  title        = {{Using GPT-6}},
  year         = 2026,
  howpublished = {OpenAI API Documentation},
  url          = {https://developers.openai.com/api/docs/guides/latest-model},
  note         = {Accessed: 2026-11-12}
}

@misc{anthropic2026opus55,
  author       = {{Anthropic}},
  title        = {{Claude Opus 5.5 System Card}},
  year         = 2026,
  howpublished = {Technical Report},
  url          = {https://www.anthropic.com/claude-opus-5-5-system-card},
  note         = {Accessed: 2026-11-12}
}

@inproceedings{parhy2026improving,
  title={Improving Animal Pose Estimation through Species Similarity Measures and Rigorous Label Definition},
  author={Parhy, Medhashree and Chanchani, Shaan and Kim, Claire and Mansky, Josh and Pan, Zian and Thakre, Parth and Chen, Haoyu and Reibman, Amy R},
  booktitle=WACV,
  pages={5662--5671},
  year=2026,
  organization={IEEE}
}

@inproceedings{perazzi2016benchmark,
  title={A benchmark dataset and evaluation methodology for video object segmentation},
  author={Perazzi, Federico and Pont-Tuset, Jordi and McWilliams, Brian and Van Gool, Luc and Gross, Markus and Sorkine-Hornung, Alexander},
  booktitle=CVPR,
  pages={724--732},
  year=2016
}

@inproceedings{scharstein2014high,
  title={High-resolution stereo datasets with subpixel-accurate ground truth},
  author={Scharstein, Daniel and Hirschm{\"u}ller, Heiko and Kitajima, York and Krathwohl, Greg and Ne{\v{s}}i{\'c}, Nera and Wang, Xi and Westling, Porter},
  booktitle={German Conf. Pattern Recog.},
  pages={31--42},
  year=2014,
  organization={Springer}
}

@inproceedings{biggs2018creatures,
  title={Creatures great and {SMAL}: Recovering the shape and motion of animals from video},
  author={Biggs, Benjamin and Roddick, Thomas and Fitzgibbon, Andrew and Cipolla, Roberto},
  booktitle=ACCV,
  pages={3--19},
  year=2018,
  organization={Springer}
}
}

%%%%%%%%% SUPPLEMENTARY MATERIAL
% Compiled after the references, as in the CVPR template, so that cross-references
% between the paper and the supplementary resolve. Before submission, split the PDF:
% the main paper ends after the references; the supplementary starts at the page
% titled "Supplementary Material" (page numbering restarts at 1).
\clearpage
\setcounter{page}{1}
\renewcommand{\thepage}{S\arabic{page}}
\maketitlesupplementary

% Supplementary counters and anchors.
\setcounter{section}{0}
\setcounter{figure}{0}
\setcounter{table}{0}
\setcounter{equation}{0}
\renewcommand{\thesection}{S\arabic{section}}
\renewcommand{\thefigure}{S\arabic{figure}}
\renewcommand{\thetable}{S\arabic{table}}
\renewcommand{\theequation}{S\arabic{equation}}
\renewcommand{\theHsection}{supp.\arabic{section}}
\renewcommand{\theHfigure}{supp.\arabic{figure}}
\renewcommand{\theHtable}{supp.\arabic{table}}
\renewcommand{\theHequation}{supp.\arabic{equation}}

\noindent We detail the anatomical conventions and inputs (\cref{supp:conventions}), benchmark construction (\cref{supp:benchmark}), evaluation protocol (\cref{supp:metrics}), and implementation (\cref{supp:agent}), followed by experimental configurations (\cref{supp:setup}), the AP-10K protocol (\cref{supp:ap10k}), and additional analyses (\cref{supp:analysis}).
Citations refer to the main-paper bibliography.

%-------------------------------------------------------------------------
\section{Anatomical Conventions and Input Settings}
\label{supp:conventions}

\noindent\textbf{Anatomical granularity.}
The reference convention represents articulations, appendage attachments, anatomical terminals, and samples along continuous flexible structures, rather than individual bones or arbitrary surface points.
A joint is placed at the center of the articulation, generally beneath the skin; a limb ends at its last joint, not at a toe, claw, or hoof tip.
The head is represented by the skull base and skull front, excluding facial keypoints, horns, antlers, and tusks.
Fins and flippers are represented at their attachments and distal ends, while additional articulations are included where appropriate to the animal.

\noindent\textbf{Point vocabulary.}
VerteSkel defines 41 discrete point classes, comprising 26 joints or attachments and 15 terminals (\cref{tab:supp_classes}).
Twenty-four classes are bilateral; \texttt{left\_} and \texttt{right\_} refer to the animal's sides, not the viewer's.
The four additional types \texttt{neck\_k}, \texttt{spine\_k}, \texttt{tail\_k}, and \texttt{trunk\_k} designate numbered samples along flexible chains and are not included in the 41-class count.
% Supplementary table: anatomical point vocabulary.
\begin{table*}[t]
\centering
\caption{\textbf{VerteSkel anatomical point classes.} The 41 point classes comprise 26 joints or attachment landmarks and 15 terminals; bilateral classes include left and right counterparts when applicable. The four variable-length sample types are listed separately and do not contribute to this class count.}
\label{tab:supp_classes}
\setlength{\tabcolsep}{5pt}
\renewcommand{\arraystretch}{1.12}
\begin{tabular}{@{}p{0.13\textwidth}p{0.42\textwidth}p{0.38\textwidth}@{}}
\toprule
Region & Joints and attachment classes (26) & Terminal classes (15) \\
\midrule
Axial & \texttt{skull\_base}, \texttt{neck\_base}, \texttt{pelvis}, \texttt{tail\_base} & \texttt{skull\_front}, \texttt{tail\_tip} \\
Forelimb and\\ wing & \texttt{shoulder}, \texttt{elbow}, \texttt{wrist}, \texttt{front\_hoof}, \texttt{forepaw}, \texttt{knuckle}, \texttt{wing\_elbow}, \texttt{wing\_wrist} & \texttt{wing\_tip} \\
Hindlimb & \texttt{hip}, \texttt{knee}, \texttt{ankle}, \texttt{hind\_hoof}, \texttt{hindpaw}, \texttt{toe\_base} & --- \\
Fins and\\ flippers & \texttt{pectoral\_fin\_base}, \texttt{pelvic\_fin\_base}, \texttt{dorsal\_fin\_base}, \texttt{second\_dorsal\_fin\_base}, \texttt{anal\_fin\_base}, \texttt{flipper\_base}, \texttt{hind\_flipper\_base} & \texttt{pectoral\_fin\_tip}, \texttt{pelvic\_fin\_tip}, \texttt{dorsal\_fin\_tip}, \texttt{second\_dorsal\_fin\_tip}, \texttt{anal\_fin\_tip}, \texttt{tail\_fin\_upper\_tip}, \texttt{tail\_fin\_lower\_tip}, \texttt{tail\_fin\_tip}, \texttt{fluke\_tip}, \texttt{flipper\_tip}, \texttt{hind\_flipper\_tip} \\
Trunk & \texttt{trunk\_base} & \texttt{trunk\_tip} \\
\midrule
\multicolumn{3}{@{}l@{}}{\textit{Flexible-chain sample types (not point classes):} \texttt{neck\_k}, \texttt{spine\_k}, \texttt{tail\_k}, \texttt{trunk\_k}.} \\
\bottomrule
\end{tabular}
\end{table*}

\noindent\textbf{Flexible chains.}
Neck samples connect the skull base to the neck base; spine samples trace the dorsal column toward the pelvis or posterior endpoint; tail and trunk samples follow their respective midlines from base to tip.
For fish and limbless animals, the column is represented by spine samples rather than a prescribed neck--spine--tail partition, with separate tail sampling where an appendage such as a ray's whip tail requires it.
Sample count depends on the image: annotators add points along a bend until the straight segment between neighboring samples remains on the structure.
Samples are connected in anatomical order, and no fixed density or identical point-to-point correspondence is required across annotations.

\noindent\textbf{Applicability and placement status.}
A point applicable to the animal remains in the reference graph even if no coordinate can be justified; it is then marked \emph{not locatable} rather than omitted.
Visible and inferred references carry coordinates, with the latter supported by indirect image evidence such as neighboring parts or pose.
Predictions distinguish observed, inferred, and pruned landmarks, and retain a reason for pruning when the part is absent or its location is unsupported.
These conventions separate an anatomically absent part from an existing but unlocatable one without requiring every hidden joint to be assigned a position.

\noindent\textbf{Inputs.}
The Open configuration receives the photograph and shared anatomical instructions, including a non-exhaustive vocabulary of common point names but no image-specific inventory, definitions, connectivity, body-plan label, or species identity.
The agent may declare anatomically appropriate names outside that vocabulary.
Oracle adds the image's reference point names and textual placement definitions, without providing their connectivity, coordinates, or statuses.
Fixed-17 supplies the same 17 AP-10K names irrespective of the depicted animal's anatomy.

%-------------------------------------------------------------------------
\section{VerteSkel Benchmark Details}
\label{supp:benchmark}

\subsection{Image Collection and Anatomical Diversity}

\noindent\textbf{Image collection.}
VerteSkel contains 100 iNaturalist~\cite{van2018inaturalist} photographs from distinct vertebrate taxa, spanning 91 families and 45 orders: 45 mammals, 25 birds, 12 reptiles, 12 fish, and 6 amphibians.
Candidate taxa were selected to cover familiar and less common anatomy under class-level quotas; photographs were screened for one identifiable animal, interpretable articulations, and adequate framing while retaining variation in viewpoint, pose, and occlusion.
Images are distributed under their original licenses (91 CC BY-NC, 5 CC BY, 3 CC0, and 1 CC BY-SA), with per-image attribution and source metadata retained for release.
No taxon is repeated, and VerteSkel is used for evaluation rather than training.
VerteSkel prioritizes anatomical diversity and carefully adjudicated references over large-scale image collection, following precedents of focused benchmarks, such as in video segmentation~\cite{perazzi2016benchmark} and high-precision stereo reconstruction~\cite{scharstein2014high}.

\noindent\textbf{Body plans and morphological traits.}
The images cover ten body plans (\cref{tab:supp_bodyplans}), which specify commonly applicable axial and appendage landmarks but do not prescribe coordinates or chain-sample counts.
Morphological traits modify these lists for structures such as absent tails, rigid wings, additional dorsal fins, and prehensile or whip-like tails.
Body-plan and trait labels are benchmark metadata and are withheld from the evaluated methods.
\begin{table}[t]
\centering
\caption{\textbf{VerteSkel body plans and reference statuses.} Counts refer to discrete point landmarks; chain samples are represented separately by the number of reference curves.}
\label{tab:supp_bodyplans}
\setlength{\tabcolsep}{3pt}
\begin{tabular}{@{}lrrrrr@{}}
\toprule
Body plan & Images & Vis. & Inf. & Unloc. & Curves \\
\midrule
Clawed quadruped & 36 & 369 & 269 & 144 & 84 \\
Bird & 25 & 138 & 287 & 107 & 65 \\
Fish & 12 & 81 & 58 & 32 & 14 \\
Hoofed quadruped & 9 & 101 & 67 & 30 & 23 \\
Primate & 6 & 58 & 44 & 26 & 14 \\
Bat & 3 & 34 & 18 & 10 & 6 \\
Pinniped & 3 & 26 & 12 & 6 & 6 \\
Limbless & 3 & 6 & 3 & 0 & 3 \\
Cetacean-like & 2 & 9 & 8 & 3 & 2 \\
Sea turtle & 1 & 5 & 7 & 2 & 2 \\
\midrule
\textbf{Total} & \textbf{100} & \textbf{827} & \textbf{773} & \textbf{360} & \textbf{219} \\
\bottomrule
\end{tabular}
\end{table}

% TODO FIGURE: Replace each box with a real VerteSkel image and the adjudicated skeleton overlay.
% Choose one reference example per body plan, retaining a consistent color legend.
\begin{figure*}[t]
\centering
\includegraphics[width=\textwidth]{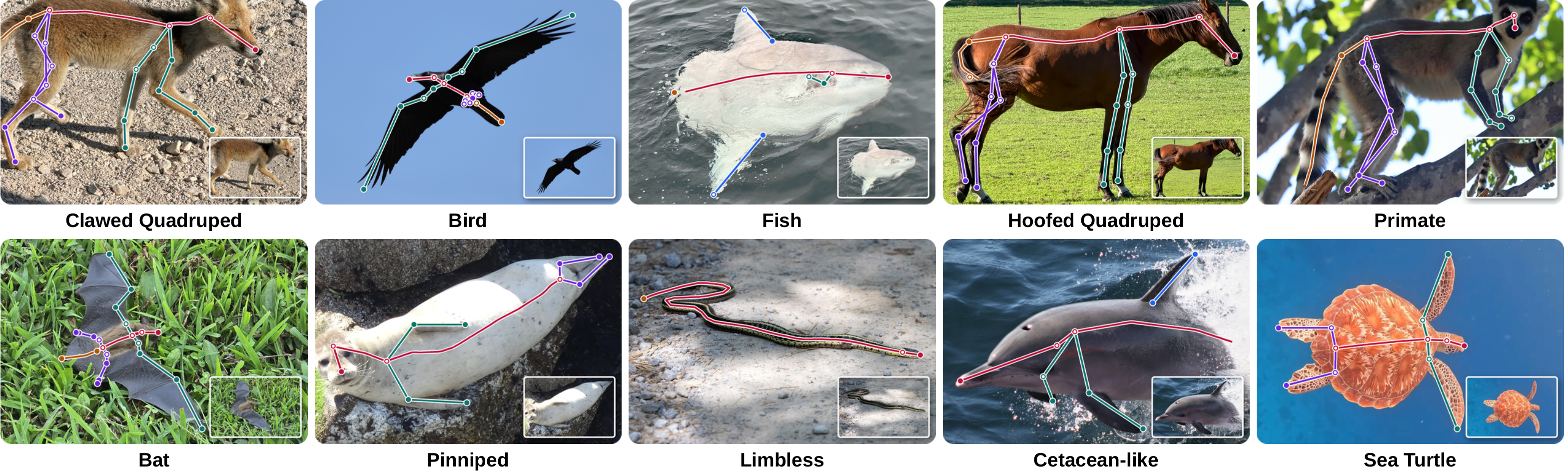}
\caption{
\textbf{VerteSkel reference annotations.}
Representative examples from the ten body plans in our benchmark, illustrating diverse vertebrate anatomy, appendage structures, and variable-length anatomical chains.
All skeletons are expert-adjudicated references.
Only landmarks with reference coordinates are visualized; anatomically applicable but unlocatable landmarks are omitted.
Zoom in for details.
}
\label{fig:supp_gallery}
\end{figure*}

\subsection{Annotation and Adjudication}

\noindent\textbf{Independent annotations.}
Three annotators independently drew a skeleton for each image, yielding 300 records.
The custom interface began with the image as an empty canvas and allowed annotators to name, add, remove, and connect points, set placement statuses, and trace flexible chains.
It showed image-specific suggested landmark names and definitions derived from the body plan and morphology, but did not prefill the skeleton or prevent additional names.
Shared guidelines specified anatomical depth, the animal's own left and right, the end of each limb, curvature-dependent chain sampling, and the distinction between indirectly supported and unlocatable hidden anatomy.
Annotators could not view one another's submissions, and OSKA predictions were not used to construct the annotation records.

\noindent\textbf{Expert adjudication.}
An expert with anatomical knowledge reviewed every reference skeleton and determined the final landmark applicability, statuses, and connectivity.
For located landmarks, reference coordinates were obtained from the coordinate-wise median of the expert's placement and annotator placements passing a robust, class- and status-dependent outlier check.
Flexible curves were first resampled uniformly along arc length before consolidation.
Diagnostic scripts and AI-assisted inspection surfaced possible errors; final rulings and all reference changes were made or approved by the expert.
This process preserved independent source annotations while producing a consistent adjudicated reference.

\subsection{Reference Statistics and Annotation Ambiguity}

\noindent\textbf{Reference inventory.}
The 100 reference skeletons contain 1{,}960 discrete landmarks: 827 visible, 773 inferred, and 360 not locatable; this count excludes intermediate chain samples.
The separate curve representation contains 65 neck, 100 spine, 53 tail, and 1 trunk traces.
To avoid aggregates dominated by extremely rare classes, the role-level evaluation includes classes present on at least five images, retaining 1{,}575 located landmarks and 218 curves; all classes remain in the annotation release.

\begin{figure*}[t]
\centering
\includegraphics[width=\textwidth]{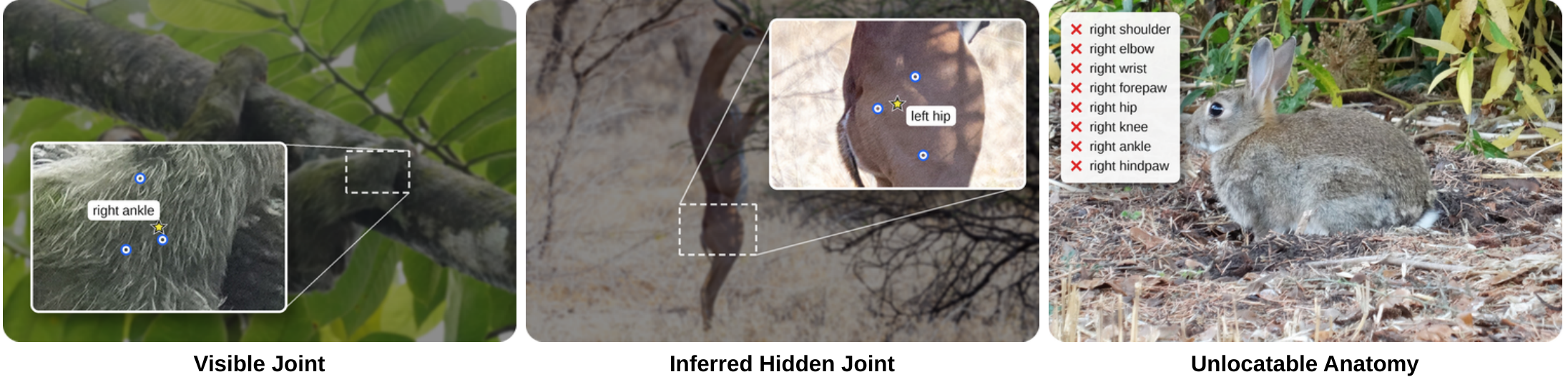}
\caption{
\textbf{Annotation support and placement ambiguity.}
Examples of a directly observed ankle (left), an inferred hidden hip with greater inter-annotator disagreement (middle), and anatomically applicable but unlocatable limb landmarks (right).
{\color{blue}Blue} circles indicate individual annotator placements, {\color{gold}yellow} stars mark the adjudicated reference locations.
Crosses in the list denote landmarks for which no image coordinate is assigned.
}
\label{fig:supp_annotation}
\end{figure*}

\noindent\textbf{Annotation disagreement.}
The principal disagreement is not always whether a joint exists, but where its hidden articulation should be placed.
Different annotators can agree that a hidden joint belongs in the skeleton while placing it at different positions, and ambiguous occlusions can also yield different decisions about whether any coordinate is justified.
The reference's final visibility and placement statuses were adjudicated under consistent rules and need not equal the raw annotators' original status labels.
\Cref{fig:supp_annotation} illustrates how the reference distinguishes a directly supported joint, a hidden but constrained joint, and a structure that remains in the graph without a coordinate.
% TODO FIGURE: Annotator overlays and referee positions/statuses.

%-------------------------------------------------------------------------
\section{Evaluation Protocol Details}
\label{supp:metrics}

\subsection{Class Correspondence and Point Localization}

\noindent\textbf{Name-to-class mapping.}
Names are normalized to lowercase underscore-separated forms, with animal-side prefixes preserved and numbered chain samples mapped to their corresponding sample type.
A fixed correspondence table resolves synonyms and morphological variants using, in order, image-specific, trait, body-plan, and generic rules.
The body-plan and trait metadata are assigned as part of the benchmark, not supplied by the model or inferred from its predictions; mapping never uses coordinates or evaluation scores.
An unambiguous class name maps directly when no override applies, while names without a supported correspondence remain unmatched.
Placed points mapped to anatomically inapplicable classes count against fidelity, whereas unmatched names are neither rewarded nor automatically treated as errors.
Duplicate assignments to the same class do not yield additional correct matches.

\noindent\textbf{Scale and point errors.}
The image scale $s$ is the square root of the area of the bounding box enclosing annotator and expert point placements, excluding distal tail and wing portions.
Long tails and extended wings can substantially enlarge the bounding box relative to the animal's main body, making a fixed normalized threshold overly permissive for other anatomical landmarks.
This exclusion keeps the localization tolerance more comparable across different body plans and appendage configurations.
For a placed point $q_c$ mapped to a located reference point $r_c$ of class $c$, the normalized error is
\begin{equation}
 d_c=\frac{\lVert q_c-r_c\rVert_2}{s}.
 \label{eq:supp_dist}
\end{equation}
The headline threshold is $\alpha=0.05$; threshold sensitivity is evaluated up to $0.20$.

\noindent\textbf{Coverage and fidelity.}
Let $R_K$ contain the located reference landmarks of role $K\in\{\mathrm{joint},\mathrm{terminal}\}$ and $P_K$ contain placed predictions mapped to located classes or anatomically inapplicable classes.
With $d_c=\infty$ for missing or pruned reference classes and for placed points mapped to inapplicable classes, the pooled scores are
\begin{align}
 \mathrm{Cov}_K(\alpha)&=\frac{\sum_{c\in R_K}\mathbf{1}[d_c\leq\alpha]}{|R_K|},\notag\\
 \mathrm{Fid}_K(\alpha)&=\frac{\sum_{q\in P_K}\mathbf{1}[d_q\leq\alpha]}{|P_K|}.
 \label{eq:supp_covfid}
\end{align}
Assignments are by anatomical class, not a distance-based optimization.
A reference point marked not locatable contributes to neither localization denominator; a corresponding placed prediction is assessed separately as an unsupported placement.
Duplicate or unmatched predicted names are excluded from point fidelity, with duplicates treated as missing for reference coverage.
Joint scores are additionally separated by visible and inferred reference status, and the headline role aggregates exclude classes listed on fewer than five images.

\subsection{Flexible Chains and Connectivity}

\noindent\textbf{Order-preserving curve correspondence.}
Reference chain traces are consolidated after resampling at 50 equally spaced arc-length positions, while both the predicted and reference polylines are resampled for scoring at intervals no greater than $0.01s$.
A dynamic program minimizes coupled Euclidean distances under monotone steps, assigning each neck, spine, or tail reference piece a contiguous, ordered interval of the predicted axial path.
Adjacent pieces meet at shared boundaries, and extra predicted path positions outside the aligned interval do not alter its correspondence.
Coverage is the fraction of reference samples with a coupled prediction within $\alpha s$; fidelity is the analogous fraction of aligned predicted samples.
A missing segment, or an assigned interval with fewer than two points, receives zero for both measures.
The final segment score averages eligible image--chain pairs, making it insensitive to arbitrary differences in sampling density.

\noindent\textbf{Class-matched connectivity.}
The evaluator contracts unnamed intermediate vertices and variable-length chain samples to anatomical anchors, then compares reference and predicted class edges after excluding edges incident on unlocatable reference landmarks.
The tail-attachment edge is omitted because alternative axial-chain partitions can represent the same anatomy.
With $E_P^I$ and $E_R^I$ denoting the resulting class-edge sets on image $I$, the micro-averaged score is
\begin{equation}
 \mathrm{EdgeF1}=\frac{2\sum_I|E_P^I\cap E_R^I|}{\sum_I|E_P^I|+\sum_I|E_R^I|}.
 \label{eq:supp_edgef1}
\end{equation}
Incorrect attachments produce both a missing reference edge and an incorrect predicted edge; edges to inapplicable mapped classes are counted as false positives.
The score measures adjacency in the matched anatomical representation, rather than the accuracy of the corresponding coordinates.

\subsection{Unsupported Placements and Evaluation Scope}

\noindent\textbf{Unlocatable references.}
The \emph{Unloc. placed} metric is the fraction of anatomically applicable, not-locatable reference classes for which a method reports coordinates, associated by class identity without requiring a reference position.
It measures unsupported placements for represented anatomy, not every possible false-positive landmark.

\noindent\textbf{Far-side joints.}
The far-side subset comprises inferred reference joints from the side opposite the referee's annotated visible trunk side, excluding images with no defined left or right view.
We report its area-under-threshold score as mean coverage over $\alpha\in\{0,0.01,\ldots,0.20\}$, treating unplaced points as misses.

\noindent\textbf{Evaluation scope.}
The protocol permits equally valid representations with different numbers of intermediate samples or differing anatomical nomenclature, for which exact inventory equality would be misleading.
It consequently evaluates located reference anatomy, flexible-chain geometry, and connectivity among mapped classes, without exhaustively scoring additional unmapped anatomy.
This distinction matters especially when an additional predicted joint is anatomically plausible but lies outside the benchmark's selected level of detail.

%-------------------------------------------------------------------------
\section{OSKA Implementation Details}
\label{supp:agent}

\subsection{Stages, Actions, and Persistent State}

\noindent\textbf{Stage scheduling.}
The framework schedules detection, global planning, structural declaration, landmark grounding, and bounded verification; stage transitions are not generated freely by the VLM.
A detector supplies a subject region, the plan specifies one axial part followed by its branches, and each part declares its landmarks before resolving them individually.
In the full configuration, a mask and reconstruction are accepted before per-part grounding; the 2D configuration omits this stage entirely.
A stage terminates when its required decisions are resolved or its turn allowance is exhausted, in which case any unresolved landmarks remain explicitly unplaced.

\noindent\textbf{Structured actions and validation.}
The agent can inspect the photograph through crops, zooms, and overlays; declare keypoints and parent--child edges; describe a target; pick an image location; place it with an observed or inferred status; or prune it with a reason.
The framework rejects duplicate names, cyclic attachments, invalid placement frames, out-of-image picks, and inferred placements without a recorded supporting basis.
Coordinates selected in transformed inspection views are converted numerically to the original photograph's pixel frame before entering the state.
The original-image pick remains the output coordinate even when an additional 3D ray is supplied.

\noindent\textbf{Prompts and state.}
Open and Oracle execute the same stage prompts, with the Oracle names and definitions inserted only when supplied.
The declaration instructions require the model to include every applicable articulation or endpoint, while allowing a point to remain coordinate-less when the image does not constrain it; they prohibit arbitrary surface landmarks and require distinct names and anatomically valid parentage.
The workspace retains the plan, part assignments, declared graph, image-space placements, statuses, and evidence or pruning records.
Each plan, part, and critic stage starts a fresh conversation; completed dialogues are discarded, while the relevant structured state and rendered observations remain available to later stages.
The complete prompt text and action schemas will accompany the released implementation.

\noindent\textbf{Verification.}
Plan, part, and whole-skeleton critics review the current image and state for uncovered parts, inconsistent laterality, and invalid or implausible attachments.
Each review may trigger one correction, which is validated by the framework without starting another review cycle.
The critics therefore check structural consistency but do not independently optimize the numerical placement error.

\subsection{Auxiliary 3D Geometry}
\label{supp:3d}

\noindent\textbf{Reconstruction and body frame.}
The full configuration uses SAM~3~\cite{carion2026sam} to obtain candidate subject masks and SAM~3D Objects~\cite{chen2026sam3d} to reconstruct a textured mesh.
The VLM selects a mask and accepts a reconstruction after inspecting its projection against the photograph; a run without an accepted reconstruction stops.
Camera alignment is provided by the reconstructed pose and intrinsics, rather than separately fitted to ground-truth geometry.
Estimated anterior--posterior, dorsal--ventral, and left--right axes define six orthographic viewing directions.
These renderings supply geometric hypotheses for hidden anatomy without replacing the photograph as the source of 2D placements.

\noindent\textbf{Cross-view rays.}
When placing a point, the agent may select an auxiliary point on an orthographic view, defining a ray in the reconstructed frame in addition to the photograph ray.
For two rays $r_1(\lambda)=o_1+\lambda d_1$ and $r_2(\mu)=o_2+\mu d_2$, their closest-approach midpoint supplies a depth hypothesis and consistency diagnostics.
The framework exports the photograph pick rather than a reprojected coordinate from the mesh, so auxiliary depth need not be accepted as the final placement.

\noindent\textbf{Bilateral symmetry.}
For a near-side landmark at 3D position $q$, a candidate far-side position can be reflected across an estimated torso plane with center $c$ and unit normal $n$:
\begin{equation}
 q'=q-2\big((q-c)\cdot n\big)n.
 \label{eq:supp_mirror}
\end{equation}
The plane is initialized from the estimated body frame and can be refined from the mesh surface when suitable torso landmarks are available.
The reflected point is projected into the input image as a candidate, not a mandatory placement; reconstructed hidden geometry may be inaccurate even when its visible silhouette agrees with the photograph.

%-------------------------------------------------------------------------
\section{Experimental Setup Details}
\label{supp:setup}

\subsection{Inference and Development Protocol}

\noindent\textbf{Inference limits.}
The reported full agent uses GPT-6 Astra (\texttt{openai/gpt-6-astra}), with stage-specific turn caps and an output limit of 8{,}192 tokens per VLM response.
The per-image allowance of 800{,}000 uncached input tokens was never exhausted, so stage and grounding turn caps were the operative limits.
One execution per image is reported, and incomplete but parsable outputs remain in the evaluation.
\Cref{tab:supp_resources} reports requests, image inspections, runtime, and approximate API expenditure, which depends on the model prices and execution environment.

\begin{table*}[t]
\centering
\caption{
\textbf{Inference resources and joint coverage on VerteSkel.}
All configurations are evaluated on 100 images.
Joint coverage (\%) uses the normalized threshold $\alpha=0.05$.
VLM requests and inspections are median counts per image; wall time and cost are means.
Times include queuing and depend on the execution environment.
Estimated API costs exclude local GPU expenses.
}
\label{tab:supp_resources}
\small
\setlength{\tabcolsep}{6pt}
\begin{tabular}{@{}lrrrrr@{}}
\toprule
Configuration
& Joint Cov. (\%)$\uparrow$
& VLM requests
& Crops / zooms
& Wall time (min)
& API cost / image (\$) \\
\midrule
OSKA Open, full
& 58.7 & 104 & 8 / 7 & 30.2 & 2.49 \\
OSKA Oracle, full
& 61.2 & 103 & 9 / 7 & 38.3 & 2.37 \\
OSKA Oracle, no 3D
& 61.7 & 94 & 8 / 6 & 6.3 & 1.46 \\
OSKA Oracle, whole skeleton
& 59.0 & 68 & 6 / 5 & 7.5 & 1.49 \\
OSKA Oracle, no looking
& 57.6 & 89 & 0 / 0 & 10.3 & 1.80 \\
\midrule
Direct VLM, Open
& 47.2 & 1 & 0 / 0 & 0.2 & 0.04 \\
Single prompt, Open
& 48.4 & 1 & 0 / 0 & 0.8 & 0.06 \\
\bottomrule
\end{tabular}
\end{table*}

\noindent\textbf{Development protocol.}
The core OSKA framework was developed on images outside VerteSkel, prior to benchmark construction.
Selected VerteSkel examples were subsequently inspected for qualitative debugging, while aggregate benchmark scores were never used for model or configuration selection.

\subsection{Baseline Interfaces}

\noindent\textbf{Fixed and Oracle baselines.}
X-Pose~\cite{yang2024xpose} and Rex-Omni~\cite{jiang2026rexomni} use the 17 AP-10K names in the Fixed-17 setting, with generic or species-specific category prompts as indicated in the main results.
GKDT-H~\cite{lu2026gkdt} receives textual definitions in a single forward pass, whereas MolmoPoint-8B~\cite{clark2026molmopoint} uses one pointing request per Oracle landmark.
Outputs without a supported graph interface are evaluated for localization only, and no released baseline checkpoint is fine-tuned on VerteSkel.

\noindent\textbf{One-shot VLM controls.}
Direct GPT-6 Astra predicts a skeleton with its names, statuses, coordinates, and parents in one structured response; its Open variant receives the general naming instructions in place of reference definitions.
The single-prompt variant consolidates OSKA's procedural instructions but likewise produces the answer in one response, without intermediate tool observations or committed state.
Both one-shot controls allow up to 32{,}768 output tokens, and missing or unparsable outputs are included as misses.

\noindent\textbf{Backbone study.}
The Open backbone experiments retain the same stage prompts, tools, and budgets with GPT-6.1 Sol, GPT-6.1 Terra, and Claude Opus 5.5.
Completion denotes normal procedural termination; it does not measure skeleton accuracy, and all valid partial outputs are scored.

%-------------------------------------------------------------------------
\section{Conventional Localization on AP-10K}
\label{supp:ap10k}

\noindent\textbf{Image selection.}
We evaluate 200 images from AP-10K~\cite{yu2021ap10k} test split~1, spanning 48 species and retaining the official 17-keypoint annotations.
Candidates with exactly one annotated instance were sampled using fixed random seeds, then visually screened to exclude ambiguous subjects, additional animals, and severely truncated examples.
The resulting sample contains 2{,}202 labeled keypoints, and no evaluated method receives a ground-truth box or species label.

\noindent\textbf{Scoring.}
Every method produces one instance per image; for methods returning several detections, the highest-scoring instance is retained where detection scores are available.
OKS-based average recall (AR) is averaged over thresholds 0.50--0.95 in steps of 0.05, with AR@0.5 and AR@0.75 reported separately~\cite{lin2014coco}.
PCK@0.05 uses the longer side of the annotated bounding box for normalization, and missing labeled landmarks are scored as misses.
OSKA and MolmoPoint receive textual definitions of the 17 keypoints, whereas X-Pose and Rex-Omni use their names.
X-Pose and Rex-Omni include AP-10K in their training data; GKDT-H is omitted because 138 sampled images occur in its training partition.
The experiment measures fixed-schema localization under these differing interfaces, rather than open-schema construction.

%-------------------------------------------------------------------------
\section{Additional Results and Analysis}
\label{supp:analysis}

% Numeric tables may float ahead of the related S7 prose.
\begin{table}[t]
\centering
\caption{\textbf{Joint coverage by anatomical body plan} (\%, $\alpha=0.05$).
The body-plan categories are disjoint, and $J$ counts located, eligible reference joints.
Results for plans represented by only one to three images are descriptive, not estimates of population-level performance.}
\label{tab:supp_bodyplan_performance}
\setlength{\tabcolsep}{2pt}
\begin{tabular}{@{}lrrcccc@{}}
\toprule
& & & \multicolumn{2}{c}{Open} & \multicolumn{2}{c}{Oracle} \\
\cmidrule(lr){4-5}\cmidrule(l){6-7}
Body plan & $N$ & $J$ & Direct & OSKA & Direct & OSKA \\
\midrule
Clawed quadruped & 36 & 582 & 48.5 & 62.4 & 47.4 & 61.5 \\
Bird & 25 & 348 & 36.2 & 51.1 & 38.5 & 57.5 \\
Fish & 12 & 57 & 56.1 & 57.9 & 73.7 & 70.2 \\
Hoofed quadruped & 9 & 154 & 59.7 & 68.2 & 56.5 & 70.8 \\
Primate & 6 & 95 & 48.4 & 45.3 & 52.6 & 43.2 \\
Bat & 3 & 44 & 54.5 & 61.4 & 59.1 & 70.5 \\
Pinniped & 3 & 20 & 35.0 & 50.0 & 45.0 & 55.0 \\
Limbless & 3 & 3 & 100.0 & 100.0 & 66.7 & 100.0 \\
Cetacean & 2 & 9 & 55.6 & 66.7 & 66.7 & 88.9 \\
Sea turtle & 1 & 5 & 100.0 & 100.0 & 100.0 & 100.0 \\
\midrule
\textbf{All} & \textbf{100} & \textbf{1,317} & \textbf{47.2} & \textbf{58.7} & \textbf{48.4} & \textbf{61.2} \\
\bottomrule
\end{tabular}
\end{table}

\begin{table}[t]
\centering
\caption{\textbf{Reference-defined exploratory subsets: joint coverage} (\%, $\alpha=0.05$).
``Rare plans'' comprises the five body plans represented by at most three images each.
``Low observed fraction'' selects 25 images using the observed/applicable joint fraction, excluding three conventionally inferred anchors (skull base, neck base, pelvis) only when defining membership; scoring retains the full eligible-joint set.
Subsets are descriptive, and the two selections can overlap.}
\label{tab:supp_challenge}
\setlength{\tabcolsep}{2pt}
\begin{tabular}{@{}lrrcccc@{}}
\toprule
& & & \multicolumn{2}{c}{Open} & \multicolumn{2}{c}{Oracle} \\
\cmidrule(lr){4-5}\cmidrule(l){6-7}
Subset & $N$ & $J$ & Direct & OSKA & Direct & OSKA \\
\midrule
Rare plans & 12 & 81 & 54.3 & 63.0 & 59.3 & 71.6 \\
Other plans & 88 & 1,236 & 46.8 & 58.4 & 47.7 & 60.5 \\
\addlinespace[3pt]
Low observed & 25 & 275 & 36.7 & 44.7 & 38.9 & 51.3 \\
Other images & 75 & 1,042 & 50.0 & 62.4 & 50.9 & 63.8 \\
\bottomrule
\end{tabular}
\end{table}

% Wide figure is declared early to keep the supplementary comparison
% near its related analysis without creating a figure-only last page.
% TODO FIGURE: Replace boxes with selected, equally rendered method outputs.
% Optionally use 041 tarsier, 012 big brown bat, 065 penguin; avoid images already in main Figure 4.
\begin{figure*}[t]
\centering
\includegraphics[width=\textwidth]{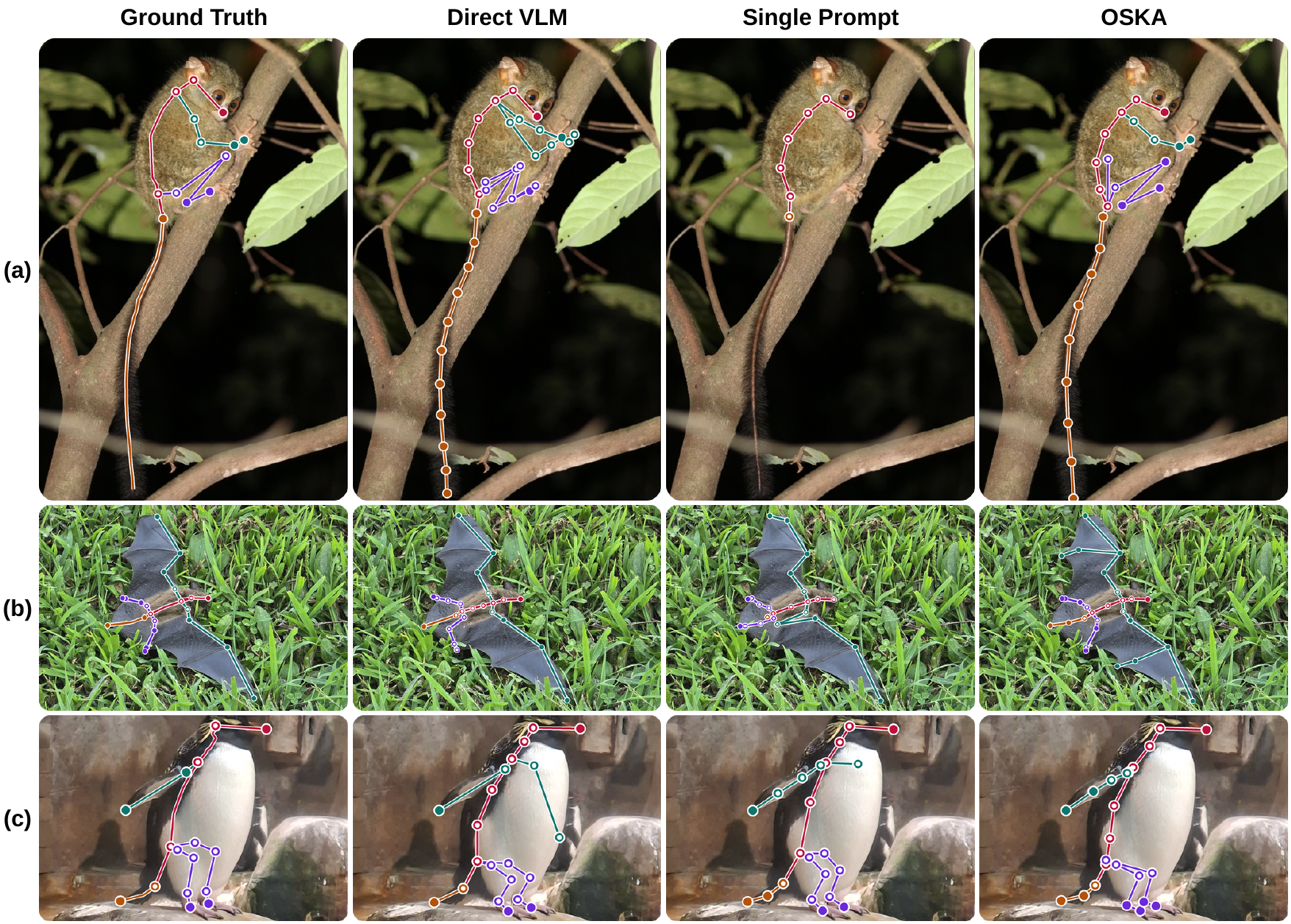}
\caption{
\textbf{Additional qualitative comparisons.}
Columns show the adjudicated reference, direct VLM prediction, single-prompt generation, and OSKA.
(a) \textbf{Tarsier (Open):} The single-prompt prediction represents the axial structure but omits the limbs, whereas OSKA constructs the appendages and tail.
(b) \textbf{Bat (Oracle):} OSKA more accurately grounds articulated wing and limb landmarks.
(c) \textbf{Penguin (Oracle):} Occluded articulations remain difficult to localize even when landmark definitions are supplied.
}
\label{fig:supp_qualitative}
\end{figure*}

\subsection{Statistical Reliability and Anatomical Subsets}

\noindent\textbf{Paired bootstrap.}
We draw 10{,}000 bootstrap samples of the 100 images with replacement, recomputing pooled joint scores for each paired sample.
The direct-to-OSKA improvements have positive 95\% confidence intervals in both settings, whereas the much smaller Open-to-Oracle difference and the difference from human agreement have intervals spanning zero.
Human agreement is not an independent performance ceiling: the adjudicated reference partly incorporates the same annotations, and its score averages three annotator slots.

\begin{figure}[t]
\centering
\begin{tikzpicture}[x=1cm,y=0.44cm]
  \newcommand{\fx}[1]{3.55+0.175*(#1)}
  \newcommand{\cirow}[6]{%
    \node[anchor=east,font=\scriptsize]
      at (2.48,#1) {#2};%
    \draw[#6,line width=1.15pt]
      ({\fx{#3}},#1) -- ({\fx{#5}},#1);%
    \draw[#6,line width=0.8pt]
      ({\fx{#3}},{#1-0.11}) --
      ({\fx{#3}},{#1+0.11});%
    \draw[#6,line width=0.8pt]
      ({\fx{#5}},{#1-0.11}) --
      ({\fx{#5}},{#1+0.11});%
    \fill[#6] ({\fx{#4}},#1) circle (1.35pt);%
    \node[anchor=west,font=\scriptsize]
      at (7.42,#1) {$+#4$};%
  }

  \foreach \v in {-5,0,5,10,15,20} {
    \draw[black!12]
      ({\fx{\v}},0.90) -- ({\fx{\v}},6.13);
    \node[font=\tiny,anchor=north]
      at ({\fx{\v}},0.77) {\v};
  }

  \draw[black!55,densely dashed]
    ({\fx{0}},0.90) -- ({\fx{0}},6.13);

  \cirow{5.80}{Cov. (Open)}
    {6.2}{11.5}{16.9}{blue!65!black}
  \cirow{4.90}{Cov. (Oracle)}
    {7.3}{12.8}{18.4}{blue!65!black}
  \cirow{4.00}{Fid. (Open)}
    {9.6}{14.8}{20.1}{blue!65!black}
  \cirow{3.10}{Fid. (Oracle)}
    {9.8}{15.3}{21.0}{blue!65!black}

  \draw[black!16] (0,2.65) -- (8.07,2.65);

  \cirow{2.20}{Oracle $-$ Open}
    {-0.3}{2.5}{5.4}{black!65}
  \cirow{1.30}{Open $-$ Human}
    {-4.3}{0.8}{5.6}{black!65}

  \node[anchor=north,font=\scriptsize]
    at (5.1,0.16) {Difference (percentage points)};
\end{tikzpicture}
\caption{
\textbf{Paired image-bootstrap confidence intervals.}
Point estimates (dots) and 95\% confidence intervals (bars) for joint coverage (Cov.) and fidelity (Fid.) at $\alpha=0.05$, using 10{,}000 paired image resamples.
The first four rows compare OSKA against direct prediction; the remaining rows compare OSKA Oracle against Open and OSKA Open against human agreement.
}
\label{fig:supp_bootstrap}
\end{figure}
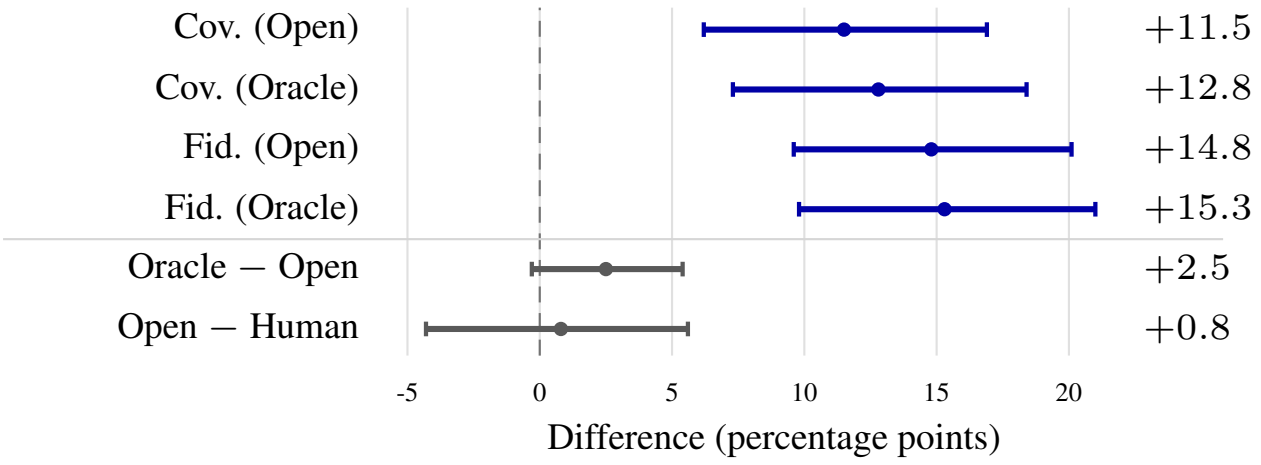

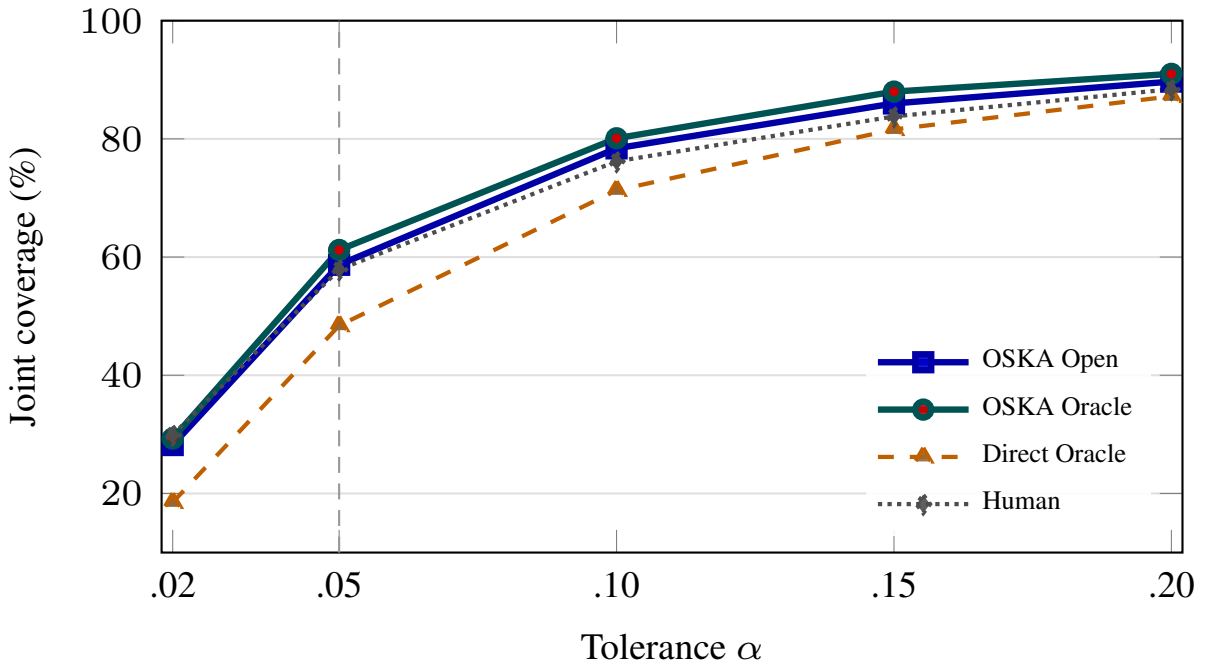
\begin{figure}[t]
\centering
\begin{tikzpicture}
\begin{axis}[
  width=\columnwidth,
  height=5.1cm,
  xmin=0.018, xmax=0.202,
  ymin=10, ymax=100,
  xtick={0.02,0.05,0.10,0.15,0.20},
  xticklabels={.02,.05,.10,.15,.20},
  ytick={20,40,60,80,100},
  xlabel={Tolerance $\alpha$},
  ylabel={Joint coverage (\%)},
  tick label style={font=\scriptsize},
  label style={font=\scriptsize},
  grid=major,
  xmajorgrids=false,
  grid style={black!12},
  legend pos=south east,
  legend style={
    font=\tiny,
    draw=none,
    fill=white,
    fill opacity=0.9,
    text opacity=1,
    inner sep=1.5pt,
    cells={anchor=west}
  },
  legend cell align=left,
  legend columns=1,
]

\addplot+[
  blue!65!black,
  very thick,
  mark=square*,
  mark size=1.5pt
] coordinates {
  (0.02,28.2) (0.05,58.7) (0.10,78.4)
  (0.15,86.0) (0.20,89.7)
};
\addlegendentry{OSKA Open}

\addplot+[
  teal!65!black,
  very thick,
  mark=*,
  mark size=1.5pt
] coordinates {
  (0.02,29.3) (0.05,61.2) (0.10,80.1)
  (0.15,88.0) (0.20,91.0)
};
\addlegendentry{OSKA Oracle}

\addplot+[
  orange!75!black,
  thick,
  dashed,
  mark=triangle*,
  mark size=1.7pt
] coordinates {
  (0.02,18.5) (0.05,48.4) (0.10,71.3)
  (0.15,81.6) (0.20,87.2)
};
\addlegendentry{Direct Oracle}

\addplot+[
  black!70,
  thick,
  densely dotted,
  mark=diamond*,
  mark size=1.7pt
] coordinates {
  (0.02,29.9) (0.05,57.9) (0.10,76.2)
  (0.15,83.8) (0.20,88.4)
};
\addlegendentry{Human}

\draw[black!40,densely dashed]
  (axis cs:0.05,10) --
  (axis cs:0.05,100);

\end{axis}
\end{tikzpicture}
\caption{
\textbf{Localization tolerance sensitivity.}
Joint coverage across normalized localization thresholds $\alpha$.
The vertical dashed line marks the primary evaluation threshold $\alpha=0.05$.
}
\label{fig:supp_thresholds}
\end{figure}

\noindent\textbf{Localization tolerance and anatomy.}
\Cref{fig:supp_thresholds} shows joint coverage across localization thresholds; \cref{tab:supp_subgroups,tab:supp_bodyplan_performance} report results by vertebrate class and by benchmark body plan.
Performance varies across anatomical groups, including cases in which direct prediction has higher coverage, so the overall improvement does not imply uniform superiority on every morphology.
The smallest body-plan groups contain one to three images and very few scored joints; their values should not be extrapolated to the corresponding animal populations.

\begin{table}[t]
\centering
\caption{\textbf{Joint coverage by vertebrate class} (\%, $\alpha=0.05$).
$N$ is the number of images, and $J$ the number of located, eligible reference joints; scores pool joint-level counts within each group.}
\label{tab:supp_subgroups}
\setlength{\tabcolsep}{2pt}
\begin{tabular}{@{}lrrcccc@{}}
\toprule
& & & \multicolumn{2}{c}{Open} & \multicolumn{2}{c}{Oracle} \\
\cmidrule(lr){4-5}\cmidrule(l){6-7}
Vertebrate class & $N$ & $J$ & Direct & OSKA & Direct & OSKA \\
\midrule
Mammals & 45 & 688 & 46.2 & 57.4 & 46.1 & 57.7 \\
Birds & 25 & 348 & 36.2 & 51.1 & 38.5 & 57.5 \\
Reptiles & 12 & 126 & 71.4 & 80.2 & 65.9 & 79.4 \\
Fish & 12 & 57 & 56.1 & 57.9 & 73.7 & 70.2 \\
Amphibians & 6 & 98 & 57.1 & 67.3 & 62.2 & 70.4 \\
\midrule
\textbf{All} & \textbf{100} & \textbf{1,317} & \textbf{47.2} & \textbf{58.7} & \textbf{48.4} & \textbf{61.2} \\
\bottomrule
\end{tabular}
\end{table}

\noindent\textbf{Reference-defined subsets.}
We consider two exploratory partitions whose membership does not use method predictions: body plans occurring on at most three benchmark images, and the 25 images with the lowest observed fraction of applicable reference joints after omitting the three conventionally inferred axial anchors from subset selection.
All reported coverage scores nevertheless use the full set of eligible reference joints.
The latter subset measures the amount of directly observed reference anatomy, not pose deformation or occlusion alone; image membership can also reflect body-plan composition and reference-status conventions.
The available deformation and viewpoint metadata have not been consistently reviewed across all images and are not used as definitive challenge labels.

\subsection{Structural Completeness in the Open Setting}

\noindent\textbf{Major anatomical chains.}
We separately count the reference appendage and axial chains for which a method produces no placed member, an outcome that can reflect either omission or deliberate withholding of an unlocatable structure.
Across 382 eligible chains, OSKA Open leaves 14 without a placed member, compared with 74 for single-prompt Open and 2 for direct Open prediction.
The near-zero count for direct prediction reflects a tendency to place hidden and unlocatable structures rather than stronger evidence that their positions are supported.
Left--right chain swaps are also less common for OSKA Open (10 chains) than for direct Open (58) and single-prompt Open (24).

\noindent\textbf{Incomplete one-shot structures.}
Among 96 parsable single-prompt Open outputs for animals with appendages, 13 contain only 2--12 axial landmarks despite identifying the appendages in their body-plan descriptions (\cref{fig:supp_qualitative}, row~(a)).
These omissions are distinct from the two responses that exhausted the output-token limit without a parsable skeleton.

\subsection{Grounding Errors and Geometric Trade-offs}

\noindent\textbf{Residual joint errors.}
At $\alpha=0.05$, Oracle OSKA misses 139 of 594 eligible visible joints.
Among these, 70 are either more than $0.10s$ from the reference or unplaced, with 24 belonging to the latter category.
For hidden joints, incorrect localization is more common, and in many cases the independent annotators also disagree substantially about the supported position.
At the point level, OSKA correctly grounds 138 landmarks missed by both one-shot VLM controls, while the reverse pattern occurs for 78 landmarks, indicating substantial improvement without uniform superiority on every image.

\noindent\textbf{What auxiliary geometry changes.}
At the $0.05$ threshold, the full configuration correctly places 11 far-side hidden joints missed by the 2D variant, while the 2D variant correctly places 6 that the full configuration misses.
However, on 52 far-side reference-pruned landmarks across 37 images, the full agent supplies a coordinate where the 2D variant prunes and the reference is not locatable; 44 of these placements follow a symmetry-based proposal.
The geometric module therefore affects the agent's willingness to place far-side anatomy more consistently than it improves the accuracy of any single symmetry hypothesis.
A convincing reconstructed silhouette is insufficient to establish that a mirrored hidden articulation has a determinate image location.

\subsection{Qualitative Comparisons}

\noindent\textbf{Representative cases.}
\Cref{fig:supp_qualitative} illustrates two distinct failure modes: incomplete anatomical structure in one-shot Open prediction, and incorrect localization of declared landmarks in the Oracle setting.
The penguin example further illustrates that anatomically plausible placements can differ substantially when the underlying articulation is occluded, so visual coherence alone does not establish accurate grounding.

\end{document}